\RequirePackage{fix-cm}
\documentclass[letterpaper,twocolumn]{article}
\usepackage[T1]{fontenc}
\usepackage{newtxtext,helvet,courier}
\usepackage[width=7in,height=9in,top=0.75in,columnsep=0.375in]{geometry}
\usepackage{microtype,placeins}
\usepackage{graphicx,booktabs,caption}
\usepackage{algorithm,algorithmic}
\usepackage{amsmath,amssymb}
\usepackage{natbib}
\setcitestyle{aysep={}}
\usepackage{titlesec}
\titleformat{\section}{\centering\large\bfseries}{\thesection}{0.6em}{}
\titleformat{\subsection}{\raggedright\bfseries\fontsize{11}{12}\selectfont}{\thesubsection}{0.6em}{}
\titlespacing*{\section}{0pt}{2ex plus .5ex minus .2ex}{3pt plus 2pt minus 1pt}
\titlespacing*{\subsection}{0pt}{2ex plus .5ex minus .2ex}{3pt plus 2pt minus 1pt}
\usepackage{xcolor}
\definecolor{CiteBlue}{HTML}{1855A0}
\definecolor{RefTeal}{HTML}{006D65}
\definecolor{URLPurple}{HTML}{713D91}
\usepackage[hyphens]{url}
\usepackage{hyperref}
\usepackage{bookmark}
\newcommand{\PaperTitle}{Replication-Free Risk-Averse Bayesian Optimization via~Disentangled~Uncertainty~Learning}
\hypersetup{
    pdftitle={\PaperTitle},
    pdfauthor={Jiaxiang Yi, Guofeng Song, Ji Cheng},
    pdflang={en},
    pdfdisplaydoctitle=true,
    colorlinks=true,
    citecolor=CiteBlue,
    linkcolor=RefTeal,
    urlcolor=URLPurple,
    bookmarksnumbered=true,
    bookmarksopen=true,
    bookmarksopenlevel=1
}

\newcommand{\MV}{\mathrm{MV}}
\newcommand{\ucb}{\mathrm{ucb}}
\newcommand{\lcb}{\mathrm{lcb}}
\newcommand{\xx}{\boldsymbol{x}}
\newcommand{\XX}{\mathcal{X}}
\newcommand{\sal}{\hat{\sigma}_{\mathrm{al}}}
\newcommand{\sep}{\hat{\sigma}_{\mathrm{ep}}}

\newtheorem{theorem}{Theorem}
\newtheorem{lemma}{Lemma}
\newtheorem{proposition}{Proposition}
\newtheorem{assumption}{Assumption}

\title{\bfseries\PaperTitle}
\author{
    \textbf{Jiaxiang Yi}\textsuperscript{1},
    \textbf{Guofeng Song}\textsuperscript{2},
    \textbf{Ji Cheng}\textsuperscript{3}\thanks{Corresponding author.}\\[3pt]
    \normalsize\textsuperscript{1}Department of Engineering Science, University of Oxford, UK\\
    \normalsize\textsuperscript{2}Department of Geoscience \& Engineering, Delft University of Technology, Delft, the Netherlands\\
    \normalsize\textsuperscript{3}Department of Computer Science, City University of Hong Kong, Hong Kong, China\\
    \normalsize\href{mailto:jiaxiang.yi@eng.ox.ac.uk}{jiaxiang.yi@eng.ox.ac.uk},
    \href{mailto:G.Song-1@tudelft.nl}{G.Song-1@tudelft.nl},
    \href{mailto:J.Cheng@my.cityu.edu.hk}{J.Cheng@my.cityu.edu.hk}
}
\date{}

\begin{document}
\maketitle
\pdfbookmark[1]{Abstract}{abstract}
{\small\begin{abstract}
Risk-averse Bayesian optimization under heteroscedastic noise seeks designs with high expected performance and low input-dependent variability. Existing risk-averse methods often estimate local noise by repeated evaluations, reducing the number of distinct designs explored under a fixed experimental budget. We propose VeRA-BO, a framework that avoids mandatory replication by learning the mean and noise-variance functions from single-realization observations. We leverage Variance estimation Bayesian Neural Networks that disentangle aleatoric uncertainty with a heteroscedastic variance network from epistemic uncertainty. The acquisition function rewards epistemic uncertainty to promote exploration and penalizes predicted aleatoric risk. We provide a surrogate-agnostic analysis showing that squared prequential residuals identify the noise variance up to a bias quadratic in the mean-estimation error, and that a confidence-calibrated sequential variant satisfies RAHBO-type regret bounds. Under comprehensive comparison with matched raw-evaluation budgets on different problems, VeRA-BO obtains the lowest mean final mean--variance regret across the tested tasks. Replication-count ablations further reveal a trade-off between design space coverage and variance estimation accuracy. The results suggest that uncertainty disentanglement is an efficient alternative to explicit replication. The implementation is available at \url{https://github.com/JiaxiangYi96/ScaleBO.git}.
\end{abstract}
}

% -------- main body --------
\section{Introduction}
\begin{figure*}[t]
\centering
\includegraphics[width=0.8\textwidth]{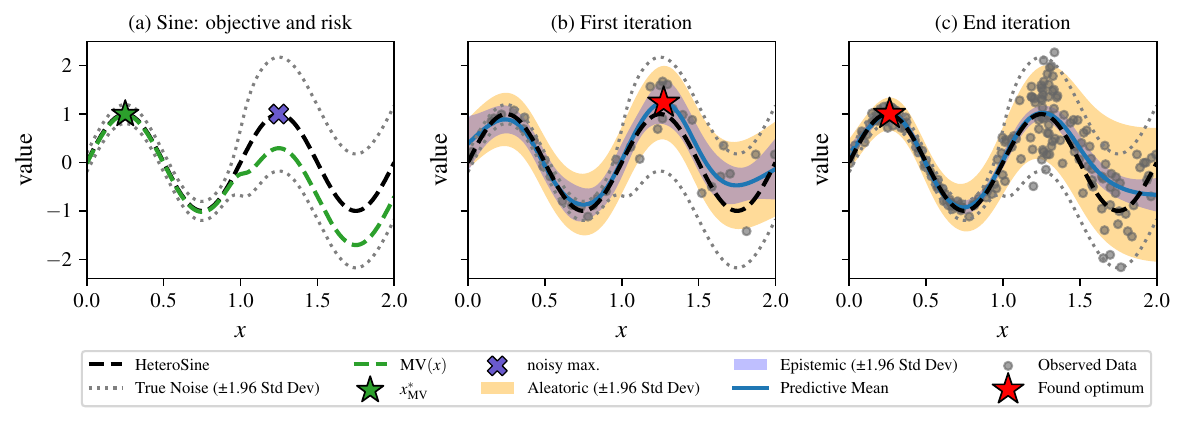}

\caption{\textbf{VeRA-BO on the heteroscedastic Sine benchmark.} (a)~$f(x)$ has two equal maxima, but the right-hand maximum lies in a substantially noisier region. $\mathrm{MV}(x)$ selects the quiet optimum $x^\star_{\mathrm{MV}}$. (b) After the first optimization round, the sparse single-realization data do not yet reliably distinguish the two maxima, and the current reported solution remains near the noisy right-hand peak. (c) By the final round, VeBNNs have recovered the elevated aleatoric uncertainty around $x\approx1.25$, while their epistemic uncertainty contracts as additional distinct sites are explored. The risk-penalized reporting rule consequently moves the returned solution from the noisy peak to $x^\star_{\mathrm{MV}}$.}
\label{fig:problems}
\end{figure*}

Bayesian optimization (BO) has become the standard tool for optimizing expensive black-box functions from noisy observations, with applications ranging from hyperparameter tuning \citep{snoek2012practical} to chemical discovery \citep{hernandez2017parallel}. Classical BO is risk-neutral: it searches for the input that maximizes the expected objective value \citep{jones1998efficient,shahriari2016taking,garnett2023bayesian}. However, in many deployment-critical applications, the reliability of a solution matters as much as its average performance. Observation noise is frequently \emph{heteroscedastic}, meaning that its variance depends on the input \citep{kersting2007most,cowen2022hebo}, so two designs with similar expected values can behave very differently (Fig.~\ref{fig:problems}a); a slightly less accurate but more stable configuration is often the better choice. Risk-averse BO formalizes this preference through the classical mean--variance (MV) objective \citep{markowitz1952portfolio,sani2012risk}, which trades the unknown mean $f(\xx)$ against the unknown input-dependent noise variance $\rho^2(\xx)$.

A natural question is how an optimizer should \emph{learn} the noise variance while optimizing; the state-of-the-art answers with \textbf{replication}. RAHBO \citep{makarova2021risk}, the leading risk-averse heteroscedastic BO algorithm, models both $f$ and $\rho^2$ with Gaussian processes (GPs) \citep{rasmussen2006gaussian} and provides provable regret guarantees. However, it acquires its variance information by evaluating the same input $k>1$ times and feeding the resulting sample variance to the variance GP. Replication is statistically convenient because it yields unbiased variance estimates, yet expensive. For instance, with the practical choice $k=10$, $90\%$ of the budget re-measures inputs whose locations were already decided. Adaptive schemes such as BTS-RED \citep{dai2023batch} tune the number of replications to the local noise level, but still require at least two evaluations per selected input. The current risk-averse BO thus ties the acquisition of risk information to repeated measurement, and this replication tax is heaviest exactly where BO is most valuable: \emph{when each evaluation is a costly experiment}.

In this paper, we argue that replication is not intrinsic to risk-averse BO; it is merely one mechanism for making the noise variance identifiable. The same information is present, more diffusely, in single-realization observations scattered across the input space, provided the surrogate model can \emph{disentangle} the two sources of predictive uncertainty: \emph{aleatoric} uncertainty, the irreducible observation noise that constitutes the risk to be avoided, and \emph{epistemic} uncertainty, the reducible model uncertainty that should drive exploration \citep{kendall2017uncertainties,depeweg2018decomposition, yi26a_VeBNN}. A GP with an unknown noise model conflates the two at any single input, because one measurement cannot distinguish the mean from a large noise draw; replication breaks the tie pointwise. A surrogate that represents both uncertainties explicitly can instead pool residuals across neighboring inputs and recover a smooth noise landscape without ever querying the same point twice.

We operationalize this idea with \emph{Variance estimation Bayesian Neural Networks} (\textbf{VeBNNs}) \citep{yi26a_VeBNN}: a mean network whose posterior is sampled with preconditioned stochastic-gradient Langevin dynamics (pSGLD) \citep{welling2011bayesian,li2016preconditioned}, trained cooperatively with a variance network that captures the input-dependent noise under a heteroscedastic Gaussian likelihood \citep{nix1994estimating,kendall2017uncertainties}. The particle spread of the mean network predicts the epistemic uncertainty $\sep(\xx)$, while the variance network accounts for the aleatoric uncertainty $\sal(\xx)$. On top of this disentangled representation, we build a risk-averse UCB acquisition that adds an epistemic bonus and subtracts an aleatoric penalty, selecting batches of $q$ candidates per round through Monte Carlo batch optimization \citep{balandat2020botorch}; each round evaluates $q$ previously unexplored designs exactly once, so the entire budget goes to new candidate locations.

\textbf{Contributions.} (i)~\emph{Method}: we introduce \emph{VeRA-BO} (Variance estimation Risk-Averse Bayesian Optimization), a replication-free framework for risk-averse heteroscedastic BO that learns the mean--variance landscape from single-realization observations by disentangling aleatoric from epistemic uncertainty, a disentangled risk-averse batch acquisition, and a risk-penalized reporting rule in the spirit of \citet{makarova2021risk}. (ii)~\emph{Analysis}: a surrogate-agnostic package with a prequential variance-identification lemma, a regret theorem showing that the confidence-calibrated sequential variant inherits RAHBO-type guarantees, and a plug-in consistency bound separating coverage from estimation error. (iii)~\emph{Evaluation}: under strictly matched raw-evaluation budgets against GP-UCB \citep{chowdhury2017kernelized}, RAHBO \citep{makarova2021risk}, MV-BTS-RED \citep{dai2023batch}, and  KS-MLHGP \citep{FAZA2025114202} on two synthetic and two real-world heteroscedastic benchmarks, VeRA-BO obtains the lowest mean final mean--variance regret in every tested setting, and replication-count ablations reveal a two-sided dilemma, with coverage-limited problems rewarding fewer replicates and estimation-limited problems rewarding more, that only the replication-free method escapes.

\section{Related Work}
\textbf{Bayesian optimization.} BO is a risk-neutral method that combines a probabilistic surrogate, classically a GP, with an acquisition function such as expected improvement (EI) \citep{jones1998efficient}, upper confidence bounds (UCB) \citep{srinivas2010gaussian,chowdhury2017kernelized}, or Thompson sampling (TS) \citep{kandasamy2018parallelised}; batch extensions select several points per iteration \citep{gonzalez2016batch,balandat2020botorch,gardner2018gpytorch}, and trust-region methods push BO to higher dimensions \citep{eriksson2019scalable}. 

\textbf{Heteroscedastic noise and replication.} Input-dependent noise has long been studied \citep{goldberg1997regression,kersting2007most,binois2018practical} and underlies practical BO \citep{cowen2022hebo,griffiths2022achieving}; bandit algorithms exploit it for faster learning \citep{kirschner2018information}, and noisy BO is studied extensively \citep{picheny2013benchmark,letham2019constrained}. When the variance must be considered, the classic recipe is replication: stochastic kriging \citep{ankenman2010stochastic} builds its noise model from repeated runs, and sequential designs trade replication against exploration \citep{binois2019replication}. In BO, RAHBO \citep{makarova2021risk} queries each point $k$ times to feed a variance GP, and BTS-RED \citep{dai2023batch} chooses the number of replications adaptively as a function of the predicted local variance.

\textbf{Risk-averse and robust BO.} Beyond expected performance, prior work optimizes worst-case values under adversarial \citep{bogunovic2018adversarially} or distributional \citep{kirschner2020distributionally} perturbations, handles uncertain inputs \citep{oliveira2019bayesian,frohlich2020noisy,daulton2022robust}, and targets risk measures such as VaR and CVaR \citep{cakmak2020bayesian,nguyen2021optimizing}. Closest to us are mean--variance formulations: risk-averse bandits \citep{sani2012risk}, MV analysis with known input distributions \citep{iwazaki2021mean}, and RAHBO \citep{makarova2021risk}, whose objective we adopt but whose replication mechanism we replace.

\textbf{Neural networks and uncertainty disentanglement.} Neural networks enable scalable BO \citep{snoek2015scalable,springenberg2016bayesian}, and recent evidence shows BNNs are competitive with GPs \citep{li2024study}. Predictive uncertainty in NNs is obtained via variational inference \citep{blundell2015weight}, dropout \citep{gal2016dropout}, deep ensembles \citep{lakshminarayanan2017simple}, or MCMC \citep{welling2011bayesian,li2016preconditioned}. The decomposition into \emph{aleatoric} and \emph{epistemic} components \citep{kendall2017uncertainties, yi26a_VeBNN} has been exploited for risk-sensitive reinforcement learning \citep{depeweg2018decomposition}. To our knowledge, we are the first to use it to eliminate replication for risk-averse BO.

\section{Preliminaries}
Let $\XX\subset\mathbb{R}^d$ be a compact input space and $f:\XX\to\mathbb{R}$ an unknown, expensive objective. Querying $\xx\in\XX$ returns $y=f(\xx)+\xi(\xx)$, where $\xi(\xx)$ is zero-mean noise, independent across queries, with unknown input-dependent variance $\rho^2(\xx)$ bounded on $\XX$. Following \citet{makarova2021risk}, we score candidate solutions with the mean--variance objective
\begin{equation}
\MV(\xx) \;=\; f(\xx) - \alpha\,\rho^{2}(\xx),
\label{eq:mv}
\end{equation}
where $\alpha\ge 0$ is the risk-aversion coefficient; $\alpha=0$ recovers risk-neutral BO. Let $\xx^{*}\in\arg\max_{\xx\in\XX}\MV(\xx)$. An optimizer is given a budget of $N$ \emph{raw function evaluations}, and after spending it reports a single solution $\hat{\xx}_N$. We assess performance by the \emph{true} risk-averse simple regret $r_N=\MV(\xx^{*})-\MV(\hat{\xx}_N)$, evaluated with the ground-truth $f$ and $\rho^2$, so that differences in the internal reporting heuristics of the compared methods cannot mask differences in the actual risk of the returned designs.

\textbf{GPs and confidence bounds.} A GP with prior $f\sim\mathcal{GP}(0,\kappa)$ has a posterior mean $\mu_t(\xx)$, a variance $\sigma_t^2(\xx)$, and high-probability confidence bounds $\lvert \mu_t(\xx)-f(\xx)\rvert\le\beta_t\sigma_t(\xx)$ under bounded-RKHS-norm regularity. GP-UCB queries $\xx_{t+1}\in\arg\max_{\xx} \mu_t(\xx)+\beta_t\sigma_t(\xx)$ with sublinear regret \citep{srinivas2010gaussian,chowdhury2017kernelized}. Crucially, $\sigma_t$ is \emph{epistemic} and vanishes as data accumulate, while the noise variance $\rho^2$ lives in the likelihood, unknown and input-dependent, preventing a single GP for risk-averse optimization tasks unless it has been disentangled. 

\textbf{Replication-based risk-averse BO.} RAHBO \citep{makarova2021risk} learns $\rho^2$ from \emph{replicates}. At round $t$ it evaluates the selected $\xx_t$ a fixed $k>1$ times and computes
\begin{equation}
\hat{m}_k(\xx_t)=\tfrac{1}{k}\textstyle\sum_{i=1}^{k}y_i(\xx_t),\;\;
\hat{s}^2_k(\xx_t)=\tfrac{\sum_{i=1}^{k}(y_i(\xx_t)-\hat{m}_k)^2}{k-1}.
\label{eq:sample-stats}
\end{equation}
A GP on the sample variances $\hat{s}^2_k$ provides confidence bounds $\ucb^{\mathrm{var}}_t,\lcb^{\mathrm{var}}_t$ on $\rho^2$, a second (heteroscedastic) GP on the sample means provides $\ucb^{f}_t$, and the next point maximizes the optimistic MV acquisition
\begin{equation}
\xx_{t+1}\in\arg\max_{\xx\in\XX}\;\ucb^{f}_t(\xx)\;-\;\alpha\,\lcb^{\mathrm{var}}_t(\xx).
\label{eq:rahbo-acq}
\end{equation}
This enjoys sublinear regret, but each round consumes $k$ evaluations at a \emph{single} site. Thus, a budget of $N$ evaluations visits only $N/k$ distinct inputs. MV-BTS-RED \citep{dai2023batch} softens the tax with adaptive replications $n_t(\xx)=\lceil \ucb_{\sigma^2}(\xx)/R^2\rceil$ clipped to $[n_{\min},n_{\max}]$, $n_{\min}\ge 2$. Either way, the variance signal is bought with evaluations that produce no new locations.

\section{Method: Replication-Free Risk-Averse BO}
Our key observation is that replication is a \emph{mechanism} for making the noise variance identifiable, not a requirement of the mean--variance objective itself. If the surrogate posterior separates what is unknown because the model has not seen enough data (epistemic) from what is irreducibly random in the observations (aleatoric), then the aleatoric component \emph{is} an estimate of $\rho^2(\xx)$, learned by pooling single-realization residuals across neighboring inputs rather than by re-measuring one input. We now describe the surrogate, the acquisition, and the reporting rule; the full procedure is summarized in Algorithm~\ref{alg:vebnn-rahbo}.

\subsection{Disentangled Surrogate: VeBNNs}
VeBNNs \citep{yi26a_VeBNN} consist of a \emph{mean network} $g_{\theta}:\XX\to\mathbb{R}$ and a \emph{variance network} $v_{\phi}:\XX\to\mathbb{R}_{>0}$ that outputs a Gamma density $\Gamma(a(\xx),b(\xx))$ over the local noise variance, whose mean $a(\xx)/b(\xx)$ is the variance estimate $v_\phi(\xx)$. The two networks are tied together by the heteroscedastic Gaussian likelihood
\begin{equation}
y\,\vert\,\xx,\theta,\phi \;\sim\; \mathcal{N}\!\bigl(g_{\theta}(\xx),\, v_{\phi}(\xx)\bigr),
\label{eq:lik}
\end{equation}
with independent Gaussian priors on the weights. 

\textbf{Cooperative training.} Each round refits VeBNNs on all single-realization observations $\mathcal{D}_n=\{(\xx_i,y_i)\}_{i=1}^{n}$ in three stages: (i)~\emph{warm-up}: mean networks are fit by minimizing MSE, including $K$-fold copies held out for residual construction; (ii)~\emph{variance learning}: the variance network is trained by the negative Gamma log-likelihood on out-of-fold squared residuals $z_i=(y_i-\hat f_{-\mathrm{fold}(i)}(\xx_i))^2$, so every target uses a mean prediction that never saw $y_i$, the prequential construction required by Lemma~\ref{lem:var}, in the spirit of mean--variance estimation networks \citep{nix1994estimating}; (iii)~\emph{Bayesian inference}: the mean network is refit on all observations and its weights are sampled using pSGLD \citep{li2016preconditioned}, retaining thinned post-burn-in iterates as particles $\{\theta_s\}_{s=1}^{S}$. If needed, steps (ii) and (iii) can be iterated to improve the disentangled performance. For more details about VeBNNs and corresponding parameter settings, refer to \citet{yi26a_VeBNN} and Appendices~\ref{app:experiments} and~\ref{app:guidance}. 

\textbf{Disentangled prediction.} The posterior-mean prediction and the two uncertainties are:
\begin{equation}
\hat{\mu}=\tfrac{1}{S}\textstyle\sum_{s} g_{\theta_s},\quad
\sep^{2}=\operatorname{Var}_{s}\!\bigl[g_{\theta_s}\bigr],\quad
\sal^{2}= v_{\hat\phi}\approx\rho^{2}.
\label{eq:epi}
\end{equation}
Epistemic uncertainty $\sep$ shrinks as observations accumulate and should be \emph{sought}; aleatoric uncertainty $\sal$ persists and should be \emph{avoided}. Replication-based methods estimate $\rho^2$ pointwise via $\hat{s}^2_k$; VeBNNs estimate it functionally, sharing strength across the input space, which is what makes single realizations sufficient.

\subsection{Risk-Averse Acquisition and Batch Selection}
Mirroring the optimistic-in-mean, pessimistic-in-risk structure of Eq.~\eqref{eq:rahbo-acq}, we score candidates with the disentangled risk-averse UCB
\begin{equation}
a_t(\xx) \;=\; \hat{\mu}(\xx) \;+\; \beta_{m}\,\sep(\xx)\;-\;\alpha\,\sal^{2}(\xx),
\label{eq:acq}
\end{equation}
where $\beta_m$ controls optimism about the unknown mean and the risk-aversion coefficient $\alpha$ of Eq.~\eqref{eq:mv} directly weights the predicted intrinsic risk; risk preference and exploration confidence are never merged. The two channels are separable only because the uncertainties are disentangled: a conflated predictive variance would simultaneously attract (exploration) and repel (risk) the search, cancelling the signal. In practice, Eq.~\eqref{eq:acq} is optimized in Monte Carlo form over the particle set: the batch $\{\xx^{(1)},\dots,\xx^{(q)}\}$ maximizes the sample-average best utility
$\smash{\frac{1}{S}\sum_{s=1}^{S}\max_{j\le q} u_s(\xx^{(j)})}$ with
$u_s(\xx)=\hat\mu(\xx)+\sqrt{\beta_m\pi/2}\,\lvert g_{\theta_s}(\xx)-\hat\mu(\xx)\rvert-\alpha\,\sal^2(\xx)$ \citep{balandat2020botorch}. Each of the $q$ points is evaluated \emph{once}. An iteration therefore costs $q$ evaluations at $q$ \emph{new} sites, exactly the price RAHBO pays for one site.

\textbf{Relation to the RAHBO acquisition.} Equation~\eqref{eq:acq} mirrors Eq.~\eqref{eq:rahbo-acq}: $\hat\mu+\beta_m\sep$ plays the role of $\ucb^{f}_t$, with the approximated Bayesian inference obtaining the epistemic width a GP obtains in closed form; and the aleatoric penalty plays the role of the variance term, furnished by the variance network instead of a second GP to sample variances. The correspondence is structural rather than exact, since RAHBO subtracts a variance \emph{lower confidence bound} where the base rule subtracts a point estimate. When the variance model carries an epistemic spread $s_\rho$, for instance, obtained from a small ensemble of variance networks, the penalty becomes the clipped lower bound $\alpha\,[\sal^2-\beta_\rho s_\rho]_+$. %, and the calibrated variant in the next section restores exactness.

\subsection{Reporting Rule}
After the budget is exhausted, in the spirit of the robust rule of \citet{makarova2021risk}, we report the evaluated input maximizing a risk-penalized plug-in score,
\begin{equation}
\hat{\xx}_N \in \arg\max_{\xx\in\mathcal{D}_N} \;\hat{\mu}(\xx) \;-\; \alpha\,\sal^{2}(\xx),
\label{eq:report}
\end{equation}
i.e., the design whose pessimistic risk-adjusted value is largest.  The reason why  Eq.~\eqref{eq:report} is reported is that optimism is right for exploration but wrong for reporting. We call it a plug-in rule deliberately: it penalizes the \emph{estimated} risk but does not subtract the mean uncertainty or add the variance estimation uncertainty, so it is not a full lower confidence bound on $\MV$; the calibrated reporting rule with these corrections, Eq.~\eqref{eq:Lt}, is the one covered by our theory. Replication-based baselines use analogous plug-in rules with their own variance estimates, so all methods are compared on equal reporting footing.

\begin{algorithm}[tb]
\caption{VeRA-BO}
\label{alg:vebnn-rahbo}
\textbf{Input}: budget $N$, batch size $q$, risk-aversion coefficient $\alpha$, confidence weight $\beta_m$, folds $K$\\
\textbf{Init}: evaluate $n_0$ Sobol points once each; $\mathcal{D}\leftarrow\{(\xx_i,y_i)\}_{i=1}^{n_0}$
\begin{algorithmic}[1]
\WHILE{$\vert\mathcal{D}\vert < N$}
\STATE Warm-up $K$-fold mean nets on $\mathcal{D}$ (MSE); form out-of-fold residuals $z_i=(y_i-\hat f_{-\mathrm{fold}(i)}(\xx_i))^2$
\STATE Fit variance net $v_\phi$ to $\{z_i\}$ by heteroscedastic Gamma NLL of Eq.~\eqref{eq:lik}.
\STATE Refit mean net on all of $\mathcal{D}$; sample particles $\{\theta_s\}_{s=1}^{S}$ with pSGLD; form $\hat\mu,\sep,\sal$
\STATE Select batch $\{\xx^{(j)}\}_{j=1}^{q}$ of unevaluated designs maximizing the $q$-batch MC version of $a_t(\xx)=\hat\mu+\beta_m\sep-\alpha\sal^2$
\STATE Evaluate each $\xx^{(j)}$ \textbf{once}; add the $q$ pairs to $\mathcal{D}$
\ENDWHILE
\STATE \textbf{return} $\hat{\xx}_N=\arg\max_{\xx\in\mathcal{D}}\hat{\mu}(\xx)-\alpha\sal^2(\xx)$
\end{algorithmic}
\end{algorithm}

\textbf{Where do the savings come from?} Under a budget of $N$ evaluations, RAHBO with $k$ replications visits $N/k$ sites and BTS-RED between $N/n_{\max}$ and $N/n_{\min}$, whereas VeRA-BO visits all $N$. The variance information lost by not replicating is recovered by smoothness: residuals at nearby single-shot queries are near-replicates, and the variance network aggregates them (Lemma~\ref{lem:var}). When $\rho^2$ is spatially incoherent, replication remains the safer mechanism.

\textbf{Computational complexity.} Exact GP updates cost $O(m^3)$ in the number of distinct sites $m$, so replication keeps the design matrix small; the replication-free surrogate trains on all $n$ current observations at $O(n)$ per minibatch epoch, i.e.\ $O(En)$ per round for $E$ epochs and $O(ETN)$ over $T$ rounds, incurred once per round. The trade is compute for evaluations: when experiments are expensive, the regime BO targets, repetition is the dominant cost and a heavier per-round refit is the cheaper currency.

\textbf{Risk versus confidence parameters.} Three distinct scalars appear: the risk-aversion coefficient $\alpha$ of the objective, which weights the aleatoric penalty in both Eq.~\eqref{eq:acq} and Eq.~\eqref{eq:report}, and one confidence parameter each for the mean model ($\beta_m$) and, in the calibrated variant, the variance model ($\beta_\rho$); risk preference and exploration confidence are never merged. The theory uses time-dependent confidence parameters where the practical algorithm fixes them; these approximations and their assumptions are discussed in Appendix~\ref{app:limitations}.

\section{Theoretical Analysis}
A replication-free optimizer must answer two questions that replication answers by construction: is $\rho^2$ identifiable at all from single-realization observations, and does the optimistic-in-mean, pessimistic-in-risk loop retain RAHBO-type guarantees once the GP posteriors are replaced by learned estimates? We answer both for the sequential ($q=1$) core of our method, in a surrogate-agnostic form: the guarantees hold for \emph{any} surrogate whose mean and variance estimates carry valid confidence radii, with the certification of such radii for a specific finite-width BNN factored out as an assumption. Here $\hat f_t$ and $\hat v_t$ denote the estimates of $f$ and of the variance function $\rho^2$ after round $t$; proofs are in Appendix~\ref{app:proofs}.

\begin{assumption}[Calibrated surrogates]\label{as:calib}
There exist radii $c^f_t(\xx)$ and $c^r_t(\xx)$ such that, with probability at least $1-\delta$, jointly for all rounds $t$ and all $\xx\in\XX$,
\begin{equation}
\lvert f(\xx)-\hat f_t(\xx)\rvert \le c^f_t(\xx),
\qquad
\lvert \rho^2(\xx)-\hat v_t(\xx)\rvert \le c^r_t(\xx).
\label{eq:calib}
\end{equation}
\end{assumption}
The radii are composite objects, e.g.\ $c^f_t=\beta^f_t s^f_t+\varepsilon^f_t$, where $s^f_t$ is an epistemic spread, $\beta^f_t$ a time-dependent confidence parameter, and $\varepsilon^f_t$ absorbs approximation and finite-particle error; for GP surrogates, Eq.~\eqref{eq:calib} reduces to the standard bounds behind Eq.~\eqref{eq:rahbo-acq}. Given radii, define the mean--variance confidence envelope
\begin{align}
U_t(\xx) &= \hat f_t(\xx)+c^f_t(\xx)-\alpha\bigl[\hat v_t(\xx)-c^r_t(\xx)\bigr],
\label{eq:Ut}\\
L_t(\xx) &= \hat f_t(\xx)-c^f_t(\xx)-\alpha\bigl[\hat v_t(\xx)+c^r_t(\xx)\bigr],
\label{eq:Lt}
\end{align}
the \emph{calibrated} acquisition and reporting rules: query a $\zeta_t$-approximate maximizer $\xx_t$ of $U_{t-1}$, and report $\hat\xx_T\in\arg\max_{\xx_t}L_{t-1}(\xx_t)$. These are the confidence-corrected counterparts of Eqs.~\eqref{eq:acq} and~\eqref{eq:report}, with the variance point estimate replaced by its lower (exploration) and upper (reporting) confidence bound, as in RAHBO.

\begin{theorem}[Regret of calibrated VeRA-BO]\label{th:regret}
Under Assumption~\ref{as:calib}, with probability at least $1-\delta$, for every round $t$,
\begin{equation}
\MV(\xx^{*})-\MV(\xx_t)\;\le\;2c^f_{t-1}(\xx_t)+2\alpha\,c^r_{t-1}(\xx_t)+\zeta_t,
\label{eq:inst}
\end{equation}
hence $R_T\le\bar R_T:=2\sum_{t\le T}c^f_{t-1}(\xx_t)+2\alpha\sum_{t\le T}c^r_{t-1}(\xx_t)+\sum_{t\le T}\zeta_t$, and the reported point satisfies $\MV(\xx^{*})-\MV(\hat\xx_T)\le \bar R_T/T$. In particular, if the radius sums and the optimization errors grow sublinearly, both the average and the reported regret vanish.
\end{theorem}
This is the same \emph{type} of guarantee as RAHBO's, whose radius sums are GP posterior widths bounded via information gain; the theorem isolates what replication was buying: calibration of the variance estimate. The next lemma supplies it without replication: let $\tilde f_{t-1}$ be any mean estimate fixed before $y_t$ is observed (a \emph{prequential} estimate, the role played by the out-of-fold predictions in Algorithm~\ref{alg:vebnn-rahbo}) and $z_t=(y_t-\tilde f_{t-1}(\xx_t))^2$.

\begin{lemma}[Single-shot variance identification]\label{lem:var}
$\mathbb{E}\bigl[z_t\mid\mathcal{H}_{t-1},\xx_t\bigr]=\rho^2(\xx_t)+b_t(\xx_t)$ with bias $0\le b_t(\xx)=(f(\xx)-\tilde f_{t-1}(\xx))^2\le (c^f_{t-1}(\xx))^2$. Consequently, any regressor $\hat q_t$ of the residual targets with confidence radius $c^q_t$ yields valid variance bounds
$\smash{\hat v^{\,\mathrm{lcb}}_t=[\hat q_t-c^q_t-(c^f_t)^2]_+}$ and $\smash{\hat v^{\,\mathrm{ucb}}_t=\hat q_t+c^q_t}$. Moreover, if $\xi(\xx)$ is sub-Gaussian, the centered residuals are sub-exponential, so $c^q_t$ must come from Bernstein-type rather than sub-Gaussian concentration.
\end{lemma}

\begin{figure*}[t]
\centering
\includegraphics[width=0.9\textwidth]{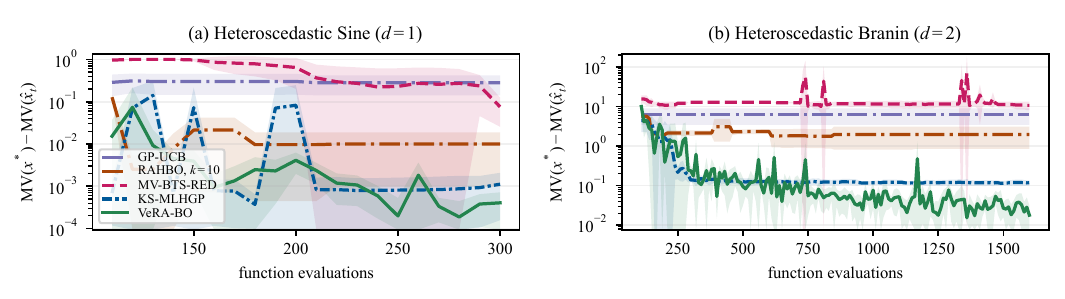}
\caption{True risk-averse simple regret of the reported solution versus raw function evaluations. VeRA-BO reaches the lowest regret with the fewest evaluations on both benchmarks; RAHBO and MV-BTS-RED pay the replication tax; GP-UCB is captured by the noisy optimum; KS-MLHGP is competitive on Sine but does not scale to Branin.}
\label{fig:regret}
\end{figure*}

Lemma~\ref{lem:var} makes the informal claim of the paper precise: prequential residuals from single realizations identify $\rho^2$ up to a bias quadratic in the mean error, hence second-order and vanishing as the mean model improves, the reason the variance network is fit to cross-fitted rather than in-sample residuals in Algorithm~\ref{alg:vebnn-rahbo}.\footnote{Table~\ref{tab:crossfit-comparison} (Appendix~\ref{app:additional}) shows that the performance of VeRA-BO is robust to cross-fitting, with similar simple regrets obtained across different $K$.} A mean-free difference-based mechanism identifies $\rho^2$ as well (remark in Appendix~\ref{app:proofs}): smoothness, not repetition, is what makes the noise landscape learnable.

Finally, a coverage-based statement requires no confidence calibration at all: a plug-in consistency bound (Proposition~\ref{prop:consistency} in Appendix~\ref{app:proofs}) shows that the simple regret of the plug-in report over the evaluated designs is at most $L_F h_N+2\varepsilon_{f,N}+2\alpha\varepsilon_{r,N}$, i.e., a \emph{coverage} term in the fill distance $h_N$, plus the two uniform \emph{disentangled-estimation} errors; for space-filling designs $h_m=O(m^{-1/d})$, so visiting $k$ times more sites at equal budget improves the coverage term by a factor of about $k^{1/d}$. Reserving a vanishing fraction of each batch for quasi-random exploration keeps the design dense without repeating a query, preserving consistency in the replication-free regime.

\textbf{From theory to the implementation.} The practical algorithm instantiates $s^f_t$ with the pSGLD particle spread and $\hat v_t$ with the cross-fitted variance network, uses fixed confidence multipliers, and selects $q=10$ points jointly; the theory analyzes the sequential calibrated core. Three gaps remain open: certifying finite-width SGMCMC spreads as uniform radii (NTK-regime neural-bandit guarantees do not transfer verbatim \citep{zhou2020neural,dai2022sample}); certifying the ensemble spread of the variance networks as a valid radius $c^r_t$; and extending Theorem~\ref{th:regret} to the batch objective. None of these gaps stems from removing replication, which is the claim this section substantiates.

\section{Experiments}
We first evaluate VeRA-BO on two synthetic benchmarks and on two hyperparameter-tuning benchmarks, comparing it with baselines and asking three questions. \textbf{Q1}: Under a strictly matched raw-evaluation budget, does replication-free optimization reach better mean--variance solutions faster? \textbf{Q2}: Does it still avoid the high-noise optima that trap risk-neutral BO? \textbf{Q3}: How is the budget redistributed across the design space? Then, we use ablation studies to guide the choice of mean surrogate and identify practical guidelines for when to use repetition-free measurements.

\subsection{Setup}
\textbf{Synthetic benchmarks.} \emph{Heteroscedastic Sine} ($d=1$), which has two equal maxima, one quiet, one noisy (Fig.~\ref{fig:problems}a). \emph{Heteroscedastic Branin} ($d=2$) has three global maxima (A, B, C; Appendix~\ref{app:experiments}) carrying decreasing noise, and the MV optimum lies near C (Fig.~\ref{fig:Branin}). On both we use $\alpha=1$, giving $\MV^{*}=0.990$ (Sine) and $\MV^{*}=-0.838$ (Branin). \textbf{Classifier-tuning benchmarks.} \emph{RF tuning} ($d=3$): a random forest fraud classifier on the credit-card fraud detection \citep{leborgne2021machine}; and \emph{XGBoost tuning} ($d=8$): an XGBoost model for Adult income prediction \citep{chen2016xgboost}. The noise in those two benchmarks comes from training randomness, i.e., each evaluation trains a model once and returns balanced accuracy on a fixed validation set. The ground truths for $f$ and $\rho^2$ are sampled using Latin hypercube. In addition, different $\alpha$ values alter the MV optima, where we use $\alpha\in\{20,100\}$ for RF and $\alpha\in\{200,1000\}$ for XGBoost. Full protocols are in Appendix~\ref{app:experiments}.

\textbf{Methods.} We compare five algorithms under the same protocol: the same raw-evaluation budget, 10 per round, 100 for initialization. In detail, GP-UCB \citep{srinivas2010gaussian} is the risk-neutral baseline with $k=10$. RAHBO \citep{makarova2021risk} runs two GPs with Eq.~\eqref{eq:rahbo-acq} and $k=10$. MV-BTS-RED \citep{dai2023batch} selects Thompson-sampled batches with adaptive $k$ in $[2,10]$. KS-MLHGP \citep{FAZA2025114202} is a replication-free baseline ($k=1$) using a heteroscedastic GP. \textbf{VeRA-BO (ours)} evaluates each selected input exactly once ($k=1$) in batches of $q=10$ via Eq.~\eqref{eq:acq}. Every method reports with its own risk-averse rule statistically, and the budgets are $N=300$ (Sine: 20 rounds), $N=1600$ (Branin: 150 rounds), $N=600$ (RF: 50 rounds), and $N=500$ (XGBoost: 40 rounds). Detailed architectures and configurations per method are in Appendix~\ref{app:experiments}.

\begin{table*}[t]
\centering
\setlength{\tabcolsep}{4pt}
\begin{small}
\begin{tabular}{@{}lccc@{\hspace{14pt}}ccc@{}}
\toprule
 & \multicolumn{3}{c@{\hspace{14pt}}}{\emph{Sine} ($N=300$, $\MV^{*}=0.990$)} & \multicolumn{3}{c}{\emph{Branin} ($N=1600$, $\MV^{*}=-0.838$)} \\
Method & $f(\hat{\xx}_N)$ & $\rho^2(\hat{\xx}_N)$ & $r_N$ & $f(\hat{\xx}_N)$ & $\rho^2(\hat{\xx}_N)$ & $r_N$ \\
\midrule
GP-UCB & $0.999 \pm 0.001$ & $0.290 \pm 0.156$ & $0.281 \pm 0.156$ & $-4.24 \pm 2.47$ & $2.78 \pm 2.05$ & $6.19 \pm 3.10$ \\
MV-BTS-RED$^{\dagger}$ & $0.925 \pm 0.056$ & $0.010 \pm 0.000$ & $0.075 \pm 0.056$ & $-8.06 \pm 3.99$ & $3.46 \pm 1.12$ & $10.68 \pm 2.87$ \\
RAHBO & $0.990 \pm 0.010$ & $0.010 \pm 0.000$ & $0.010 \pm 0.010$ & $-0.63 \pm 0.31$ & $2.18 \pm 1.06$ & $1.97 \pm 1.26$ \\
KS-MLHGP & $0.999 \pm 0.001$ & $0.010 \pm 0.000$ & $0.001 \pm 0.001$ & $-0.47 \pm 0.02$ & $0.49 \pm 0.00$ & ${0.12 \pm 0.02}$ \\
\textbf{VeRA-BO (ours)} & $1.000 \pm 0.000$ & $0.010 \pm 0.000$ & $\mathbf{0.000 \pm 0.000}$ & $-0.42 \pm 0.02$ & $0.44 \pm 0.00$ & $\mathbf{0.018 \pm 0.015}$ \\
\bottomrule
\end{tabular}
\end{small}
\caption{Ground-truth properties of the final reported design: true objective value, true noise variance, and true MV regret $r_N$. Best regret in bold. $^{\dagger}$MV-BTS-RED on Branin uses a $300$-point GP context cap for tractability at $N=1600$ (Appendix~\ref{app:experiments}).}
\label{tab:final}
\end{table*}

\begin{table*}[t]
\centering
\setlength{\tabcolsep}{4pt}
\begin{small}
\begin{tabular}{@{}lccc@{\hspace{14pt}}ccc@{}}
\toprule
 & \multicolumn{3}{c@{\hspace{14pt}}}{RF tuning, $\alpha=20$ ($\MV^{*}=0.7483$)} & \multicolumn{3}{c}{RF tuning, $\alpha=100$ ($\MV^{*}=0.7410$)} \\
Method & $f(\hat{\xx}_N)$ & $\rho^2(\hat{\xx}_N)\,[10^{-4}]$ & $r_N$ & $f(\hat{\xx}_N)$ & $\rho^2(\hat{\xx}_N)\,[10^{-4}]$ & $r_N$ \\
\midrule
GP-UCB & $0.749 \pm 0.001$ & $2.17 \pm 0.52$ & $0.0040 \pm 0.0019$ & $0.749 \pm 0.001$ & $2.17 \pm 0.52$ & $0.0140 \pm 0.0059$ \\
MV-BTS-RED & $0.749 \pm 0.001$ & $1.70 \pm 0.39$ & $0.0026 \pm 0.0014$ & $0.748 \pm 0.002$ & $1.81 \pm 0.56$ & $0.0115 \pm 0.0046$ \\
RAHBO, $k=2$ & $0.747 \pm 0.004$ & $3.58 \pm 3.31$ & $0.0088 \pm 0.0104$ & $0.747 \pm 0.005$ & $2.69 \pm 1.99$ & $0.0211 \pm 0.0245$ \\
RAHBO, $k=5$ & $0.747 \pm 0.002$ & $2.62 \pm 1.34$ & $0.0062 \pm 0.0037$ & $0.748 \pm 0.003$ & $2.22 \pm 1.11$ & $0.0156 \pm 0.0115$ \\
RAHBO, $k=10$ & $0.748 \pm 0.001$ & $2.22 \pm 0.23$ & $0.0051 \pm 0.0008$ & $0.746 \pm 0.004$ & $1.62 \pm 0.87$ & $0.0116 \pm 0.0049$ \\
KS-MLHGP & $0.749 \pm 0.001$ & $2.22 \pm 1.01$ & $0.0036 \pm 0.0029$ & $0.750 \pm 0.001$ & $1.87 \pm 0.37$ & $0.0103 \pm 0.0041$ \\
\textbf{VeRA-BO (ours)} & $0.749 \pm 0.001$ & $1.66 \pm 0.43$ & $\mathbf{0.0023 \pm 0.0016}$ & $0.748 \pm 0.002$ & $1.23 \pm 0.20$ & $\mathbf{0.0048 \pm 0.0014}$ \\
\bottomrule
\end{tabular}
\end{small}
\caption{RF hyperparameter tuning: true value, noise variance, and MV regret of the final reported configuration. Best regret in bold; GP-UCB is risk-neutral, hence $\alpha$-independent.}
\label{tab:hpo}
\end{table*}

\subsection{Results}

\textbf{Q1: Regret under matched budgets.} 
VeRA-BO achieves lower mean final MV regret than every replication-based baseline in all six settings (Tables~\ref{tab:final} and~\ref{tab:hpo}, Fig.~\ref{fig:regret}; and Table~\ref{tab:xgb} and Figs.~\ref{fig:hporegret} and~\ref{fig:xgbregret} in Appendix~\ref{app:additional}). On the synthetic benchmarks, VeRA-BO identifies the quiet optima and converges significantly faster than the replication-based methods. It also slightly outperforms the other replication-free methods on the synthetic benchmarks, and this advantage grows in higher dimensions (Tables~\ref{tab:hpo} and~\ref{tab:xgb}). On the synthetic benchmarks, VeRA-BO already achieves lower regret at initialization because it explores a wider range of locations. On the hyperparameter-tuning benchmarks, its initial performance is weaker, but it continues to improve over subsequent rounds. 

\textbf{Q2: Risk of the reported designs.}  Besides the figure regret, the true mean $f(\hat\xx)$ and true noise variance $\rho^2(\hat\xx)$ are reported (Tables~\ref{tab:final}, \ref{tab:hpo}, and~\ref{tab:xgb}). On Sine, GP-UCB and VeRA-BO both report designs with near-maximal mean, but their noise variances are $0.290$ and $0.010$, respectively. On Branin, VeRA-BO and KS-MLHGP recommend low-risk designs with mean noise variances of $0.44$ and $0.49$, respectively, while RAHBO's recommendations vary across basins (Table~\ref{tab:final} and Fig.~\ref{fig:tradeoff}). The same pattern appears in the classifier-tuning tasks for other methods, while VeRA-BO maintains consistent performance. Specifically, at the higher risk weight, VeRA-BO gives up about $0.001$ in mean balanced accuracy relative to GP-UCB on both RF and XGBoost, while reducing noise variance from $2.17$ to $1.23$ ($\times10^{-4}$) on RF and from $1.44$ to $0.86$ ($\times10^{-5}$) on XGBoost (Tables~\ref{tab:hpo} and~\ref{tab:xgb}). Figure~\ref{fig:problems}(b,c) illustrates why VeRA-BO can identify the
quiet optimum on Sine.  As observations accumulate, VeBNNs progressively disentangle epistemic uncertainty from input-dependent aleatoric risk, enabling VeRA-BO to move from the noisy maximum to the quiet mean--variance optimum without replication. Replication-based methods spend the majority of resources re-evaluating visited designs to estimate local noise. This leaves fewer chances to find the less noisy optima. Q3 studies this cost in terms of design-space coverage.

\textbf{Q3: Budget allocation.} The mechanism behind the gains is visible in the raw counts (Table~\ref{tab:throughput}, Appendix~\ref{app:additional}): at identical budgets, RAHBO converts each round's ten evaluations into one new site, MV-BTS-RED into a handful, and VeRA-BO into ten, the difference between exploring $160$ and $1600$ designs on Branin. Throughput is \emph{necessary but not sufficient}: MV-BTS-RED visits more sites than RAHBO yet is less accurate on Branin, because its grid-based Thompson sampling and capped exact-GP posterior (Appendix~\ref{app:experiments}) do not convert the extra queries into a sharp model. The controlled comparison is the ablation of Figure~\ref{fig:ablation}, where only $k$ changes: on Branin, more sites monotonically mean faster convergence, as the coverage term of Proposition~\ref{prop:consistency} predicts; the tuning benchmarks expose the opposite regime.

\subsection{Ablations}
\label{sec:ablation_studies}
\textbf{VeRA-BO is model-agnostic.} 
\label{sec:ablation_model_agnostic}
VeRA-BO (GP) replaces the BNN mean surrogate with a GP and retains the Gamma variance model, separate exploration and risk terms, and MV recommendation. It recovers both quiet synthetic optima, and for the hyper-parameter tuning tasks with different $\alpha$, both VeRA-BO (BNN) and VeRA-BO (GP) have similar performance, as summarized in Table~\ref{tab:vegp}. That is to say, the proposed VeRA-BO is model-agnostic, as long as the mean model is a Bayesian model providing mean and epistemic uncertainty.

\begin{table}[t]
\centering
\small
\setlength{\tabcolsep}{2pt}
\begin{tabular}{@{}lcc@{}}
\toprule
Setting & VeRA-BO (BNN) & VeRA-BO (GP) \\
\midrule
Sine                    & $0.000407{\pm}0.000350$ & $0.000134{\pm}0.000194$ \\
Branin                  & $0.017803{\pm}0.014922$ & $0.023912{\pm}0.005157$ \\
RF, $\alpha=20$         & $0.0023{\pm}0.0016$     & $0.0019{\pm}0.0005$ \\
RF, $\alpha=100$        & $0.0048{\pm}0.0014$     & $0.0053{\pm}0.0012$ \\
XGBoost, $\alpha=200$   & $0.0021{\pm}0.0013$     & $0.0019{\pm}0.0015$ \\
XGBoost, $\alpha=1000$  & $0.0050{\pm}0.0049$     & $0.0079{\pm}0.0071$ \\
\bottomrule
\end{tabular}
\caption{Final MV simple regret (mean $\pm$ sample standard deviation) reported for VeRA-BO with different mean surrogates, i.e., BNN and GP.}
\label{tab:vegp}
\end{table}

We favor the use of BNN because BNN is more scalable compared to GP, which costs $\mathcal{O}(N^3)$. A GP remains a
practical option for low-dimensional problems with modest evaluation budgets. Concretely, for Sine, the mean optimization wall-clock times for GP-UCB, RAHBO, MV-BTS-RED, KS-MLHGP, and VeRA-BO are $3.06$, $3.55$, $3.24$, $217.56$, and $246.98$\,s, respectively. When each evaluation requires a costly simulation or experiment, the additional modeling cost can be negligible compared with even a single evaluation. 

\textbf{The replication dial cuts both ways.} Sweeping RAHBO's $k\in\{2,5,10\}$ with everything else fixed, and placing VeRA-BO ($k=1$) at the extreme of the same dial, yields our most instructive finding: the benchmark families pull the dial in \emph{opposite} directions. On Branin (Figure~\ref{fig:ablation}, Appendix~\ref{app:additional}), regret improves monotonically as $k$ decreases: coverage is the binding constraint. On RF, the ordering \emph{reverses} (Table~\ref{tab:hpo}): $k=2$ is the worst RAHBO variant at both risk levels despite five times more sites than $k=10$: with $\rho^2\sim10^{-4}$, its sample variances carry ${\approx}141\%$ relative error, and the variance GP is fed noise. The XGBoost dial is ordered identically ($0.0201$/$0.0094$/$0.0076$ for $k{=}2/5/10$ at $\alpha=1000$). In the language of Proposition~\ref{prop:consistency}, Branin is coverage-limited ($h_N$) while both tuning benchmarks are estimation-limited ($\varepsilon_{r, N}$); no single $k$ serves both. Residual pooling escapes the dilemma by decoupling variance estimation from repetition; our method attains both the largest site count (289 of 1260 grid points, versus 28 for RAHBO-$k{=}10$) \emph{and} the most accurate risk estimates, and is the most evaluation-efficient on every benchmark.

\textbf{Further ablations} are shown in Appendix~\ref{app:additional}. We demonstrate that VeRA-BO is robust to the initialization (Table~\ref{tab:initial-size}, Appendix~\ref{app:additional}). In theory, VeRA-BO can also handle noiseless and constant noise (Table~\ref{tab:noise-controls}, Appendix~\ref{app:additional}), while we suggest using standard BO when noise variance is known to be zero or constant.

\section{Conclusion}
We showed replication can be eliminated from risk-averse Bayesian optimization under heteroscedastic noise: a Bayesian neural surrogate that disentangles aleatoric from epistemic uncertainty learns the noise landscape from single observations. Our analysis supports this: squared prequential residuals identify the variance up to a bias quadratic in the mean error, and once calibrated, the sequential optimizer inherits RAHBO-type regret bounds, so what replication buys is calibration, not identifiability. Under matched budgets, VeRA-BO attains the lowest mean final mean--variance regret on all four benchmarks; the ablations show why: replication starves coverage or variance estimation, which residual pooling avoids. Certifying SGMCMC spreads as uniform radii remains open, and multi-fidelity risk-averse Bayesian optimization would be an interesting further direction \citep{YI2026118479}.

\FloatBarrier
\bibliographystyle{aaai2027}
\bibliography{aaai2027}

\clearpage
\raggedbottom
\appendix
\setcounter{secnumdepth}{1}

\section{Limitations and Broader Impact}\label{app:limitations}

\subsection{Limitations}
\textbf{Surrogate compute.} VeBNN refits involve neural-network training and are wall-clock heavier than a GP update at small sample sizes; the trade reverses as the number of observations grows, since minibatch training scales linearly while exact GP inference scales cubically. Ablation shows that it is possible to change the BNN with a GP for the mean surrogate, which can benefit for the small sample size problems. In addition, when evaluations are cheap and abundant, a replication-based GP method that keeps its design matrix small may be preferable.

\textbf{Heuristic confidence quantities.} The practical algorithm uses fixed confidence multipliers and reports with the plug-in rule of Eq.~\eqref{eq:report}. These are pragmatic choices shared with the practical sections of \citet{makarova2021risk} and \citet{dai2023batch}, and the theoretical analysis makes explicit which guarantees survive them and which require the calibrated variant. Most importantly, neither the pSGLD particle spread nor the ensemble spread of the variance networks is a certified confidence radius: a badly initialized variance estimate could in principle suppress exploration of a region that is actually quiet, a failure mode the calibrated acquisition of the theory section is designed to rule out. Although we have shown in the ablation of the initialization sample size in Appendix~\ref{app:additional} that it has limited impact on the performance of VeRA-BO, we should try to avoid bad initializations, for instance, too small a number of samples. We have included a practical recommendation of a failure mode to watch in Appendix~\ref{app:guidance}. 

\textbf{Scope of the empirical evidence.} Our experiments cover two low-dimensional synthetic benchmarks and two hyperparameter-tuning benchmarks of three and eight dimensions, all with spatially coherent noise fields. Smoothness of $\rho^2$ is precisely the property that both the variance network and Lemma~\ref{lem:var} exploit. In principle, the proposed VeRA-BO can handle multi-modal or heavy-tailed noise by replacing the BNN with a Mixture-Density network (\citep{yi26a_VeBNN}); this would be an interesting direction for future work. Additionally, BNNs can handle large-scale or physical experimental problems; we leave this as future work due to a lack of benchmarks in the literature. 

\textbf{Batch selection.} The theory analyzes the sequential ($q=1$) core, while the implementation selects $q=10$ points jointly; for points beyond the first in a batch, the standard optimistic argument does not apply verbatim, and extending the analysis to the joint batch objective is left open.

\subsection{Broader Impact}
The method aims to reduce the number of physical experiments needed to find \emph{reliable} designs. Where evaluations correspond to wet-lab syntheses, hardware trials, or clinical assay runs, removing the replication overhead translates directly into lower material cost, energy use, and experimental burden, and the risk-averse objective itself favors solutions that behave consistently once deployed, which is the safety-relevant criterion in high-stakes applications such as process control or medical device tuning. The principal risk of the approach mirrors its limitation: the reported design is only as reliable as the learned variance estimate, and an overconfident, miscalibrated aleatoric model could under-report the true risk of a recommended solution. We therefore advocate the calibrated acquisition and reporting rules of the theory section, together with the diagnostic checks of Appendix~\ref{app:guidance}, whenever the method is used in safety-critical settings. Beyond this, the work is a foundational optimization methodology and inherits the dual-use profile of Bayesian optimization in general, without introducing new avenues for misuse.

\section{Proofs of the Theoretical Results}\label{app:proofs}

\textbf{Notation and the confidence event.} Throughout this appendix, fix $\delta\in(0,1)$ and let $\mathcal{E}$ denote the event on which the inequalities of Assumption~\ref{as:calib} hold jointly for all rounds $t$ and all $\xx\in\XX$; by assumption $\Pr(\mathcal{E})\ge 1-\delta$. All statements below are made on $\mathcal{E}$, so no further probabilistic argument is needed once $\mathcal{E}$ is fixed; if the mean and variance radii are certified separately, each at level $1-\delta/2$, a union bound yields $\Pr(\mathcal{E})\ge 1-\delta$. Recall the envelope definitions in Eqs.~\eqref{eq:Ut} and~\eqref{eq:Lt}, the $\zeta_t$-approximate acquisition rule $U_{t-1}(\xx_t)\ge\sup_{\xx\in\XX}U_{t-1}(\xx)-\zeta_t$, and the calibrated report $\hat\xx_T\in\arg\max_{\xx_t}L_{t-1}(\xx_t)$.

\textbf{Step 0: the envelope brackets the objective.} We first record the basic bracketing property used by all subsequent arguments: on $\mathcal{E}$, for every $t$ and every $\xx\in\XX$,
\begin{equation}
L_t(\xx)\;\le\;\MV(\xx)\;\le\;U_t(\xx).
\label{eq:bracket}
\end{equation}
For the upper bound, Assumption~\ref{as:calib} gives $f(\xx)\le\hat f_t(\xx)+c^f_t(\xx)$ and $\rho^2(\xx)\ge\hat v_t(\xx)-c^r_t(\xx)$; multiplying the second inequality by $-\alpha\le 0$ reverses it, so
\begin{align*}
\MV(\xx)&=f(\xx)-\alpha\rho^2(\xx)\\
&\le \bigl[\hat f_t(\xx)+c^f_t(\xx)\bigr]-\alpha\bigl[\hat v_t(\xx)-c^r_t(\xx)\bigr]=U_t(\xx).
\end{align*}
The lower bound is symmetric: $f(\xx)\ge\hat f_t(\xx)-c^f_t(\xx)$ and $-\alpha\rho^2(\xx)\ge-\alpha[\hat v_t(\xx)+c^r_t(\xx)]$ give $\MV(\xx)\ge L_t(\xx)$. Note also the width identity, immediate from the definitions:
\begin{equation}
U_t(\xx)-L_t(\xx)=2c^f_t(\xx)+2\alpha\,c^r_t(\xx).
\label{eq:width}
\end{equation}

\pdfbookmark[2]{Proof of Theorem \ref*{th:regret}}{proof.theorem}
\textbf{Proof of Theorem~\ref{th:regret}.}
Work on $\mathcal{E}$. Fix a round $t$ and chain three inequalities:
\begin{enumerate}
\item[(i)] \emph{Optimism at the optimum.} By the upper half of Eq.~\eqref{eq:bracket} applied at $\xx^{*}$,
$\MV(\xx^{*})\le U_{t-1}(\xx^{*})$.
\item[(ii)] \emph{Near-maximization.} Since $\xx^{*}\in\XX$, we have $U_{t-1}(\xx^{*})\le\sup_{\xx}U_{t-1}(\xx)$, and since $\xx_t$ is a $\zeta_t$-approximate maximizer of $U_{t-1}$, also $\sup_{\xx}U_{t-1}(\xx)\le U_{t-1}(\xx_t)+\zeta_t$.
\item[(iii)] \emph{Pessimism at the query.} By the lower half of Eq.~\eqref{eq:bracket} applied at $\xx_t$,
$\MV(\xx_t)\ge L_{t-1}(\xx_t)$, i.e.\ $-\MV(\xx_t)\le -L_{t-1}(\xx_t)$.
\end{enumerate}
Adding (i)--(iii) and inserting the width identity Eq.~\eqref{eq:width},
\begin{align*}
\MV(\xx^{*})-\MV(\xx_t)
&\le U_{t-1}(\xx_t)-L_{t-1}(\xx_t)+\zeta_t\\
&=2c^f_{t-1}(\xx_t)+2\alpha c^r_{t-1}(\xx_t)+\zeta_t,
\end{align*}
which is Eq.~\eqref{eq:inst}. The instantaneous bound holds for every $t$ on the same event $\mathcal{E}$, so summing over $t=1,\dots,T$ gives the cumulative bound
\begin{align*}
R_T&=\sum_{t=1}^{T}\bigl[\MV(\xx^{*})-\MV(\xx_t)\bigr]\\
&\le 2\sum_{t=1}^{T}c^f_{t-1}(\xx_t)+2\alpha\sum_{t=1}^{T}c^r_{t-1}(\xx_t)+\sum_{t=1}^{T}\zeta_t .
\end{align*}

It remains to control the reported point $\hat\xx_T=\xx_\tau$ with $\tau\in\arg\max_{t\le T} L_{t-1}(\xx_t)$. Two chains of inequalities suffice. First, from below: the lower half of Eq.~\eqref{eq:bracket} at $\xx_\tau$, followed by the fact that a maximum dominates the average,
\[
\MV(\hat\xx_T)\ \ge\ L_{\tau-1}(\xx_\tau)\ \ge\ \frac{1}{T}\sum_{t=1}^{T}L_{t-1}(\xx_t).
\]
Second, from above: steps (i)--(ii) hold for \emph{every} round, so $\MV(\xx^{*})\le U_{t-1}(\xx_t)+\zeta_t$ for each $t$, and averaging over $t$,
\[
\MV(\xx^{*})\ \le\ \frac{1}{T}\sum_{t=1}^{T}\bigl[U_{t-1}(\xx_t)+\zeta_t\bigr].
\]
Subtracting the first chain from the second and applying the width identity Eq.~\eqref{eq:width} termwise,
\begin{align*}
&\MV(\xx^{*})-\MV(\hat\xx_T)\\
&\quad\le \frac{1}{T}\sum_{t\le T}\bigl[U_{t-1}(\xx_t)-L_{t-1}(\xx_t)+\zeta_t\bigr]
= \frac{\bar R_T}{T},
\end{align*}
where the last equality applies the width identity Eq.~\eqref{eq:width} to every term and uses the definition of $\bar R_T$ from Theorem~\ref{th:regret}; this is the reported-point claim. Finally, if $\sum_t c^f_{t-1}(\xx_t)$, $\sum_t c^r_{t-1}(\xx_t)$, and $\sum_t\zeta_t$ are all $o(T)$, then $\bar R_T/T\to 0$, so both the average regret $R_T/T\le\bar R_T/T$ and the reported-point regret vanish as $T\to\infty$, establishing the no-regret claim. $\square$

\pdfbookmark[2]{Proof of Lemma \ref*{lem:var}}{proof.lemma}
\textbf{Proof of Lemma~\ref{lem:var}.}
Write $y_t=f(\xx_t)+\xi_t$, where, conditionally on the history $\mathcal{H}_{t-1}$ and the query $\xx_t$, the noise satisfies $\mathbb{E}[\xi_t\mid\mathcal{H}_{t-1},\xx_t]=0$ and $\mathbb{E}[\xi_t^2\mid\mathcal{H}_{t-1},\xx_t]=\rho^2(\xx_t)$. Abbreviate $\Delta_t:=f(\xx_t)-\tilde f_{t-1}(\xx_t)$. Expanding the square,
\begin{align*}
z_t&=\bigl(y_t-\tilde f_{t-1}(\xx_t)\bigr)^2
=\bigl(\Delta_t+\xi_t\bigr)^2\\
&=\Delta_t^2+2\Delta_t\,\xi_t+\xi_t^2 .
\end{align*}
The prequential requirement is what makes the cross term vanish: $\tilde f_{t-1}$ is constructed from $\mathcal{H}_{t-1}$ only, so $\Delta_t$ is $\sigma(\mathcal{H}_{t-1},\xx_t)$-measurable and can be pulled out of the conditional expectation,
$
\mathbb{E}\bigl[2\Delta_t\xi_t\mid\mathcal{H}_{t-1},\xx_t\bigr]
=2\Delta_t\,\mathbb{E}\bigl[\xi_t\mid\mathcal{H}_{t-1},\xx_t\bigr]=0 .
$
Taking conditional expectations of the expansion therefore gives
\begin{align*}
\mathbb{E}\bigl[z_t\mid\mathcal{H}_{t-1},\xx_t\bigr]
&=\rho^2(\xx_t)+\Delta_t^2\\
&=\rho^2(\xx_t)+b_t(\xx_t),
\qquad b_t=\Delta_t^2\ge 0,
\end{align*}
and on the confidence event $\mathcal{E}$, $\lvert\Delta_t\rvert\le c^f_{t-1}(\xx_t)$ implies $b_t\le(c^f_{t-1})^2$, which proves the bias claim. Had $\tilde f_{t-1}$ been fit on data including $y_t$, the cross term would correlate with $\xi_t$ and the identity would fail; this is the formal content of the prequential (or cross-fitted) requirement.

For the interval construction, let $q_t:=\rho^2+b_t$ denote the population target of the residual regression and suppose $\lvert\hat q_t(\xx)-q_t(\xx)\rvert\le c^q_t(\xx)$ on $\mathcal{E}$ (enlarging $\mathcal{E}$ by a union bound if this band is certified separately). Then, for every $\xx$:
\emph{upper bound:} $\hat q_t+c^q_t\ge q_t=\rho^2+b_t\ge\rho^2$ since $b_t\ge 0$;
\emph{lower bound:} $\hat q_t-c^q_t\le q_t=\rho^2+b_t\le\rho^2+(c^f_t)^2$, hence $\hat q_t-c^q_t-(c^f_t)^2\le\rho^2$, and clipping at zero preserves the inequality because $\rho^2\ge 0$. Thus $\hat v^{\,\mathrm{lcb}}_t\le\rho^2\le\hat v^{\,\mathrm{ucb}}_t$ pointwise, as claimed.

Finally, the tail claim. If $\xi_t$ is $\sigma$-sub-Gaussian, then $\xi_t^2$ is sub-exponential: this is the standard fact that squaring a sub-Gaussian variable produces a variable whose moment generating function exists only in a neighborhood of the origin, with sub-exponential parameters proportional to $\sigma^2$; explicitly, for absolute constants $c,C$,
$
\mathbb{E}\exp\bigl\{\lambda(\xi_t^2-\mathbb{E}\xi_t^2)\bigr\}\le\exp\bigl\{C\lambda^2\sigma^4\bigr\},
\qquad \lvert\lambda\rvert\le c/\sigma^2 .
$ The centered residual $z_t-\mathbb{E}[z_t\mid\cdot]=2\Delta_t\xi_t+(\xi_t^2-\rho^2(\xx_t))$ is the sum of a sub-Gaussian term (scaled by the bounded $\Delta_t$) and a sub-exponential term, hence sub-exponential. Consequently the concentration bands $c^q_t$ must come from Bernstein-type inequalities, which for sums of centered sub-exponential variables give deviations of order $\sqrt{v\log(1/\delta)}+b\log(1/\delta)$ rather than the purely sub-Gaussian $\sqrt{v\log(1/\delta)}$; in the sequential setting the same conclusion follows from martingale (Freedman-type) versions, since the summands are martingale differences with respect to $\{\mathcal{H}_t\}$ by the prequential construction. $\square$

\textbf{Remark (a mean-free identification mechanism).} An alternative route to variance identification needs no mean model at all: for distinct inputs, the pairwise difference statistic $d_{ij}=\tfrac12(y_i-y_j)^2$ satisfies $\lvert\mathbb{E}[d_{ij}]-\rho^2(\xx_i)\rvert\le\tfrac{L_r}{2}\lVert\xx_i-\xx_j\rVert+\tfrac{L_f^2}{2}\lVert\xx_i-\xx_j\rVert^2$ for Lipschitz $f$ and $\rho^2$, so as the design densifies, nearby single-shot observations act as approximate replicates; such difference-based estimators attain optimal nonparametric rates \citep{cai2008adaptive}. Smoothness, not repetition, is what makes the noise landscape learnable.

\begin{proposition}[Plug-in consistency]\label{prop:consistency}
Let $F=f-\alpha\rho^2$ be $L_F$-Lipschitz, let $h_N=\sup_{\xx\in\XX}\min_{\xx_i\in D_N}\lVert\xx-\xx_i\rVert$ be the fill distance of the evaluated designs, and suppose $\lVert\hat f_N-f\rVert_\infty\le\varepsilon_{f,N}$ and $\lVert\hat v_N-\rho^2\rVert_\infty\le\varepsilon_{r,N}$. Then the plug-in report $\hat\xx_N\in\arg\max_{\xx\in D_N}\hat f_N(\xx)-\alpha\hat v_N(\xx)$ satisfies
\begin{equation}
\MV(\xx^{*})-\MV(\hat\xx_N)\;\le\;L_F\,h_N+2\varepsilon_{f,N}+2\alpha\,\varepsilon_{r,N}.
\label{eq:plugin}
\end{equation}
\end{proposition}

\pdfbookmark[2]{Proof of Proposition \ref*{prop:consistency}}{proof.proposition}
\textbf{Proof of Proposition~\ref{prop:consistency}.}
Write $\widehat F_N:=\hat f_N-\alpha\hat v_N$ for the plug-in objective and note first that it tracks $\MV$ uniformly:
\begin{align*}
\lVert\widehat F_N-\MV\rVert_\infty
&=\lVert(\hat f_N-f)-\alpha(\hat v_N-\rho^2)\rVert_\infty\\
&\le\varepsilon_{f,N}+\alpha\,\varepsilon_{r,N}=:\varepsilon_N ,
\end{align*}
by the triangle inequality and the two uniform error assumptions. Next, the design covers the optimum: by definition of the fill distance there exists $\xx_c\in D_N$ with $\lVert\xx^{*}-\xx_c\rVert\le h_N$, and $L_F$-Lipschitzness of $F=\MV$ gives the coverage step
\[
\MV(\xx_c)\ \ge\ \MV(\xx^{*})-L_F\,h_N .
\]
Now chain four inequalities:
\begin{align*}
\MV(\hat\xx_N)
&\ge \widehat F_N(\hat\xx_N)-\varepsilon_N
\ge \widehat F_N(\xx_c)-\varepsilon_N\\
&\ge \MV(\xx_c)-2\varepsilon_N
\ge \MV(\xx^{*})-L_F h_N-2\varepsilon_N ,
\end{align*}
which use, in order, the uniform bound at $\hat\xx_N$, the optimality of $\hat\xx_N$ over $D_N\ni\xx_c$, the uniform bound at $\xx_c$, and the coverage step. Rearranging and substituting $\varepsilon_N=\varepsilon_{f,N}+\alpha\varepsilon_{r,N}$ yields Eq.~\eqref{eq:plugin}.

For the denseness claim used in the main text: suppose a vanishing fraction of each batch is drawn quasi-randomly, e.g.\ one Sobol point per round, or a uniform point with probability $\varepsilon_t$ where $\varepsilon_t\to0$ and $\sum_t\varepsilon_t=\infty$. In the first case the exploration subsequence is a Sobol sequence, which is dense in the compact $\XX$ by construction, so $h_N\to0$ deterministically. In the second, the conditional second Borel--Cantelli lemma guarantees infinitely many uniform draws almost surely; any fixed ball $B(\xx,\epsilon)\subseteq\XX$ has positive probability under each draw, so it is hit infinitely often almost surely, and a countable cover of $\XX$ by such balls gives $h_N\to0$ almost surely. In either variant no input is ever queried twice, so consistency is achieved entirely within the replication-free regime, and Eq.~\eqref{eq:plugin} vanishes whenever the uniform estimation errors do. $\square$

\section{Experimental Details}
\label{app:experiments}

\subsection{Benchmark Definitions}
\textbf{Heteroscedastic Sine} ($d=1$, $\XX=[0,2]$):
\begin{align}
f(x) &= \sin(2\pi x),\\
\rho(x) &= 0.5\,\mathrm{sigmoid}\bigl(30\,(x-1)\bigr) + 0.1 .
\end{align}
The two global maxima of $f$ sit at $x=0.25$ and $x=1.25$ with $f=1$. Their noise standard deviations are $\rho\approx 0.1$ and $\rho\approx 0.6$, so with $\alpha=1$ the mean--variance optimum is $x^{*}=0.25$ with $\MV^{*}=0.990$.

\textbf{Heteroscedastic Branin} ($d=2$, $\XX=[-5,10]\times[0,15]$): the objective is the negated Branin function
\begin{align}
f(\xx) ={}& -\Bigl(a\bigl(x_2 - b x_1^2 + c x_1 - r\bigr)^2\nonumber\\
&\;\; + s(1-t)\cos x_1 + s\Bigr),
\end{align}
with the standard constants $a=1$, $b=5.1/(4\pi^2)$, $c=5/\pi$, $r=6$, $s=10$, $t=1/(8\pi)$, and global maxima $f^{*}=-0.398$ at A$\,=(9.42, 2.48)$, B$\,=(\pi, 2.28)$, C$\,=(-\pi, 12.28)$. 

\begin{figure}[hbt!]
    \centering
    \includegraphics[width=\linewidth]{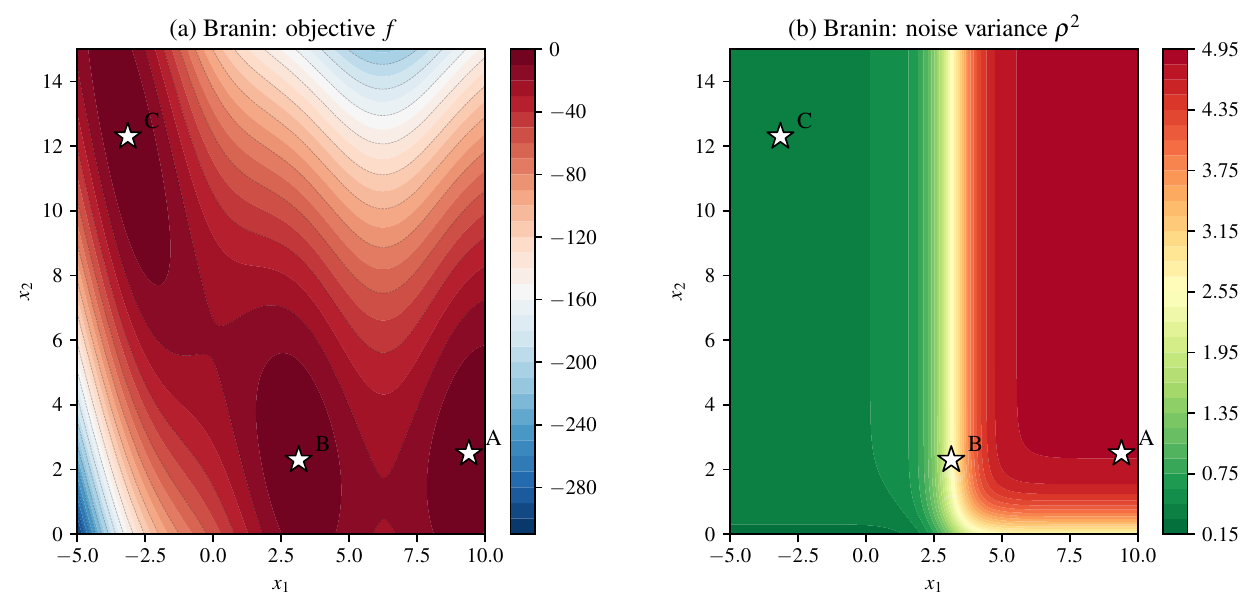}
    \caption{The objective $f$ and noise variance of the heteroscedastic Branin function. It has three optima with different variances, and point C is the best considering the noise. }
    \label{fig:Branin}
\end{figure}

The noise standard deviation is the separable sigmoid field
\begin{align}
\rho(\xx) &= \sqrt{v(x_1; 3.2)\, v(x_2; 0)},\\
v(z; s_0) &= 2\,\mathrm{sigmoid}\bigl(2(z-s_0)\bigr) + 0.2 ,
\end{align}
which makes A the noisiest and C the quietest maximum, as shown in Figure~\ref{fig:Branin}. With $\alpha=1$, the mean--variance optimum is $\xx^{*}\approx(-3.14, 12.27)$ with $\MV^{*}=-0.838$ and $\rho^2(\xx^{*})=0.44$.

\subsection{RF Hyperparameter-Tuning Benchmark}
\textbf{Task.} A random-forest fraud classifier on the credit-card transaction dataset \citep{leborgne2021machine} used by \citet{makarova2021risk}, with their search space: \texttt{n\_estimators}~$\in[1,100]$, \texttt{max\_depth}~$\in[1,15]$, \texttt{max\_features}~$\in[5,28]$, other parameters at scikit-learn defaults, inputs mapped to the unit cube. The transactions are sorted by time; the training pool is the first half and the validation set is the \emph{entire, fixed} second half (104 fraud positives). \emph{One evaluation} of a configuration draws a random $50\%$ subsample of the pool and a fresh RF random state, trains once, and scores balanced accuracy on the fixed validation set; the observation noise is therefore training randomness (data subsampling and forest randomization), it is heteroscedastic in the configuration (variance contracts roughly like $1/\texttt{n\_estimators}$ and grows with depth), and replicating an evaluation costs one full additional training.

\textbf{Tabular ground truth.} We discretize the space to a $12\times15\times7$ grid ($1260$ configurations; log-spaced tree counts, all integer depths) and evaluate every configuration $R=30$ times ($37{,}800$ trainings, ${\approx}270$ core-hours), with the $30$ subsample draws indexed and shared across configurations (common random numbers). Ground truth is $f(\xx)=$ mean and $\rho^2(\xx)=$ variance of the $30$ scores: $f$ ranges over $[0.52,0.75]$ and $\rho^2$ over $[1.7\times10^{-5},4.8\times10^{-3}]$, a $277$-fold spread. The MV optimum differs from the risk-neutral optimum at both risk levels; e.g.\ at $\alpha=100$, reporting $\arg\max f$ instead of $\arg\max\MV$ costs $0.0094$. During BO, an evaluation returns one of the $30$ stored realizations drawn uniformly with replacement, so every method faces the identical noise process, and true regret is exact.

\textbf{Protocol.} Budget $N=600$ evaluations for every method ($100$ initialization $+$ $50$ rounds $\times$ $10$), $15$ seeds, $\alpha\in\{20,100\}$. Method configurations follow the synthetic protocol: RAHBO's variance penalty and all risk-averse reporting rules use the task's $\alpha$, and MV-BTS-RED's trade-off weight is $\omega=1/(1+\alpha)$, which makes its objective proportional to $\MV$. GP-UCB is risk-neutral and $\alpha$-independent, so its $15$ runs are shared between the two risk levels.

\textbf{Evaluation protocol.} Ground-truth $\MV^{*}$ values are computed on dense grids with local refinement around the maximizer. The protocol charges every method its raw function evaluations, including initialization and replicates, and all reported curves are aligned on this axis. Random seeds $\{0,\dots,4\}$ control the Sobol initialization and the observation noise.
\subsection{XGBoost Hyperparameter-Tuning Benchmark}
\textbf{Task.} Tuning an XGBoost classifier \citep{chen2016xgboost} for income prediction on the Adult dataset \citep{kohavi1996scaling} ($48{,}842$ instances, one-hot encoded to $113$ features): a fixed $70\%$ training set, a fixed $5\%$ validation set ($2{,}442$ instances, $565$ positives), the remainder held out. \emph{One evaluation} of a configuration trains once on the full fixed training set with a fresh training seed and scores balanced accuracy on the fixed validation set. In contrast to the RF benchmark, no data are resampled between evaluations: the noise is the booster's \emph{own} training stochasticity, driven by its row- and column-subsampling hyperparameters, so the noise level is partly controlled by the configuration itself and configurations with \texttt{subsample} and \texttt{colsample\_bytree} near $1$ are nearly deterministic. The validation set is deliberately small; with a $15\%$ validation set the seed variance collapses below the risk-penalty scale and the MV and risk-neutral optima coincide at all practical $\alpha$.

\textbf{Search space and tabular ground truth.} Eight hyperparameters: \texttt{n\_estimators}~$\in[50,500]$ (log), \texttt{max\_depth}~$\in[2,12]$, \texttt{learning\_rate}~$\in[0.005,0.7]$ (log), \texttt{subsample}, \texttt{colsample\_bytree}~$\in[0.3,1]$, \texttt{min\_child\_weight}~$\in[1,20]$ (log), \texttt{reg\_lambda}~$\in[0,10]$, \texttt{gamma}~$\in[0,5]$, mapped to $[0,1]^8$. The candidate set is a $2000$-point Latin hypercube, each configuration evaluated $R=30$ times ($60{,}000$ trainings, ${\approx}30$ core-hours). The measured $\rho^2$ spans more than three orders of magnitude across configurations, and the MV argmax differs from the risk-neutral argmax at both risk levels: at $\alpha=1000$, reporting $\arg\max f$ instead of $\arg\max\MV$ costs $0.0123$.

\textbf{Protocol.} Budget $N=500$ evaluations ($100$ initialization $+$ $40$ rounds $\times$ $10$), $15$ seeds, $\alpha\in\{200,1000\}$; because $\rho^2$ here is roughly $10\times$ smaller than on the RF benchmark, $\alpha$ is $10\times$ larger, aligning the risk-penalty scale $\alpha\rho^2$ across the two tuning tasks. All method configurations are identical to the RF benchmark, with acquisitions maximized by enumeration over the $2000$ candidates.

\subsection{VeBNN Training Details}
The mean network is a fully connected $d$--$50$--$50$--$1$ network with $\tanh$ activations; the variance network is a $d$--$5$--$2$ $\tanh$ network whose Gamma output head enforces positivity of the predicted variance. Inputs are normalized to $[0,1]^d$ using the domain bounds; outputs are standardized. Weight priors are $\mathcal{N}(0,1)$. Each refit uses the three-stage cooperative schedule of Algorithm~\ref{alg:vebnn-rahbo} with the settings of Table~\ref{tab:vebnn-hp}; the cross-fitted residual targets use $K=5$ folds. The pSGLD stage retains one particle every 100 epochs after a burn-in of 1000, yielding $S=40$ particles.

\begin{table}[ht]
\centering
\begin{small}
\begin{tabular}{@{}llll@{}}
\toprule
Stage & Optimizer & LR & Epochs \\
\midrule
Warm-up (MSE) & Adam & $10^{-3}$ & 2000 \\
Variance net (NLL) & Adam & $10^{-2}$ & 10000 \\
Posterior sampling & pSGLD & $10^{-3}$ & 5000 \\
\bottomrule
\end{tabular}
\end{small}
\caption{VeBNN training settings per BO round. All stages use minibatches of size 64; pSGLD uses decay $0.9999$, burn-in 1000 epochs, thinning interval 100. Weight decay $10^{-6}$ in the warm-up stage.}
\label{tab:vebnn-hp}
\end{table}

\subsection{Baseline Configurations}
\textbf{Common protocol.} Every method spends 10 evaluations per round and 100 evaluations on initialization, split as follows: 10 Sobol points $\times$ $k=10$ replicates for GP-UCB and RAHBO, 20 points $\times$ 5 replicates for MV-BTS-RED, and 100 Sobol points $\times$ 1 evaluation for KS-MLHGP and VeRA-BO. All methods use the confidence level $1.96$: it enters the GP acquisitions as $\sqrt{\beta}$ with $\beta=1.96$, and the VeRA-BO acquisition directly as $\beta_m=1.96$.

\textbf{GP-UCB.} Heteroscedastic GP: a Mat\'ern-$5/2$ single-task GP on the $k$-replicate sample means with a fixed-noise Gaussian likelihood set to the sample variances of Eq.~\eqref{eq:sample-stats}; inputs normalized to the unit cube. Acquisition $\mu + \sqrt{\beta}\,\sigma$; one candidate per round ($q=1$), evaluated $k=10$ times. Reported point: the queried input with the largest observed sample mean.

\textbf{RAHBO.} Same mean GP as GP-UCB plus a second single-task GP on the sample variances $\hat{s}^2_k$. Acquisition of Eq.~\eqref{eq:rahbo-acq} with $\beta=\beta^{\mathrm{var}}=1.96$ (entering as $\sqrt{\beta}$) and $\gamma=1$. Reported point: $\arg\max_t \hat m_k(\xx_t) - 2\hat{s}_k(\xx_t)$.

\textbf{MV-BTS-RED.} Two GPs on empirical means and negated empirical variances with standardized outputs. Per round, inputs are drawn by Thompson sampling of $\omega f + (1-\omega)g$ with $\omega=0.5$ (equivalent to $\alpha=1$) on a discrete candidate grid ($401$ points for Sine; $41\times41$ for Branin) until the round budget $B=10$ is spent; replications per input follow $n_t=\lceil \ucb_{\sigma^2}/R^2\rceil$ clipped to $[2,10]$, with $R^2$ set adaptively from the largest observed empirical variance using $\kappa=0.3$ \citep{dai2023batch}. Reporting uses the risk-averse posterior-mean rule $\arg\max_{\xx}\;\mu_f(\xx)-\alpha\max(-\mu_g(\xx),0)$ over queried inputs. On Branin, whose $N=1600$ budget makes an exact GP over all distinct sites impractical, the two GPs are fit on the $300$ most recent observations; this scalability ceiling of exact-GP replicable design is itself consistent with the motivation for neural surrogates.

\textbf{KS-MLHGP.} We use the heteroscedastic GP surrogate \citep{FAZA2025114202}, retaining its WhiteKernel, five model updates, and 25 additional optimizer restarts. The synthetic runs select the top ten of 10,000 random candidates using the authors' pointwise acquisition with $\beta=0.2$. The tuning runs enumerate the candidate tables and rank by $\hat\mu+1.96\hat\sigma_{\rm ep}-\alpha\hat v$. The final model is refitted and recommends the evaluated point with the largest predicted MV. A query returns one observation; tabular runs allow revisits.

\textbf{VeRA-BO.} This is the default setting with BNN as the mean surrogate. We report it as VeRA-BO (BNN) in Table~\ref{tab:vegp}. Batch size $q=10$ with a single evaluation per selected input; acquisition of Eq.~\eqref{eq:acq} with $\beta_m=1.96$; reporting rule of Eq.~\eqref{eq:report}. Network architectures and the three-stage training schedule are given above.

\textbf{VeRA-BO (GP).} This instance fits a GP mean model, estimates noise variance from squared residuals with the Gamma network, and refits the GP with the estimated observation variances. The GP posterior supplies the epistemic term. The synthetic runs use joint batch selection; the tabular runs rank finite candidates. The final recommendation uses the predicted mean minus the predicted variance penalty. These are separate campaigns with the same evaluation caps and risk weights.

\textbf{Acquisition optimization.} On the continuous synthetic benchmarks, GP acquisitions are maximized by multi-start L-BFGS (5 restarts, 512 raw samples) and the $q=10$ batch acquisition of VeRA-BO uses 5 restarts and 2048 raw samples; on the tabular tuning benchmarks, all acquisitions are maximized by enumeration over the candidate sets ($1260$ configurations for RF, $2000$ for XGBoost).

\newpage
\section{Additional Results and Ablation Studies}\label{app:additional}
\begin{figure*}[tp]
\centering
\includegraphics[width=0.8\textwidth]{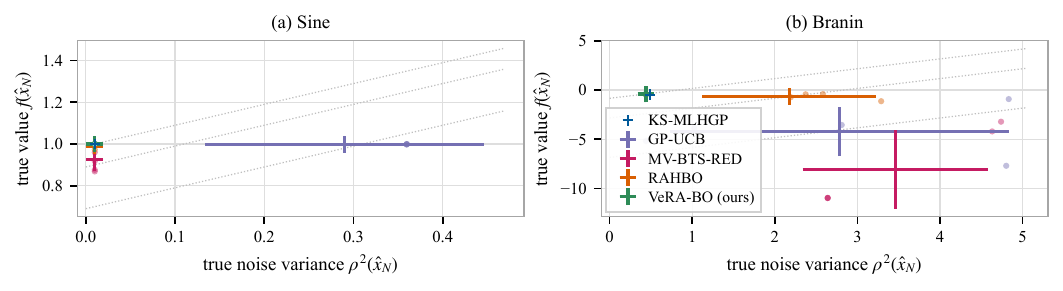}
\caption{Risk--return view of the final reported designs on the synthetic benchmarks (one marker per seed). Dotted lines are iso-MV levels; up and to the left is better. VeRA-BO concentrates at high return \emph{and} low intrinsic risk on both benchmarks.}
\label{fig:tradeoff}
\end{figure*}

\begin{figure*}[tp]
\centering
\includegraphics[width=0.8\textwidth]{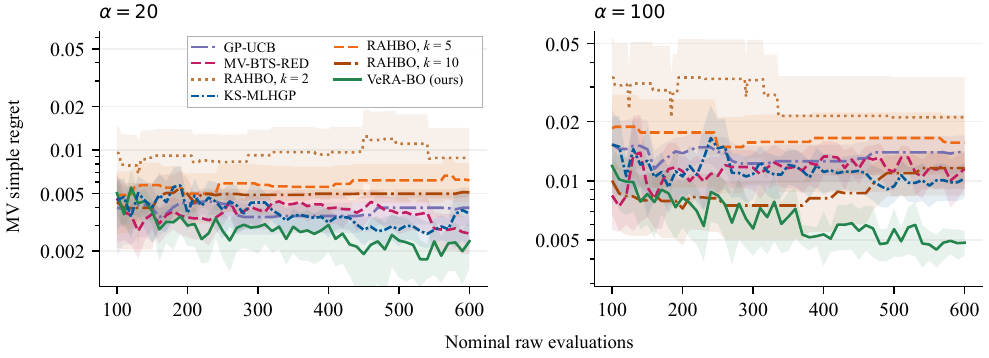}
\caption{RF hyperparameter tuning: true MV regret of the reported configuration versus raw function evaluations (log scale; mean $\pm$ 2 standard errors over 15 seeds) at $\alpha=20$ (left) and $\alpha=100$ (right). VeRA-BO is lowest at both risk levels; among the replication-based RAHBO variants the ordering is \emph{reversed} relative to Branin, with $k=2$ worst, because on this estimation-limited task small-$k$ sample variances are too noisy to steer the variance GP.}
\label{fig:hporegret}
\end{figure*}

\begin{figure*}[tp]
\centering
\includegraphics[width=0.8\textwidth]{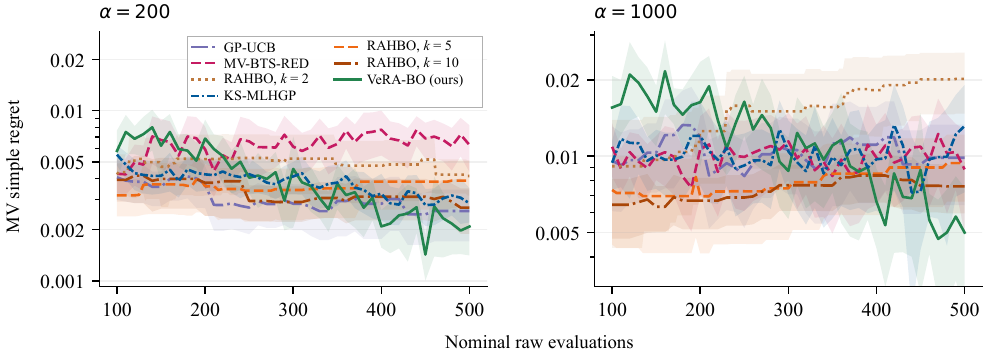}
\caption{XGBoost hyperparameter tuning on Adult: true MV regret of the reported configuration versus raw function evaluations (log scale; mean $\pm$ 2 standard errors over 15 seeds) at $\alpha=200$ (left) and $\alpha=1000$ (right). The eight-dimensional space makes coverage expensive, and the small noise variances ($\rho^2\sim10^{-5}$) make sample-variance estimation hard, so both terms of the replication dilemma act at once: RAHBO-$k{=}2$ is again the worst replication-based variant, and the replication-free method, which pools residuals across all $324$ visited configurations, is lowest at both risk levels.}
\label{fig:xgbregret}
\end{figure*}

\begin{figure*}[tp]
\centering
\includegraphics[width=0.44\textwidth]{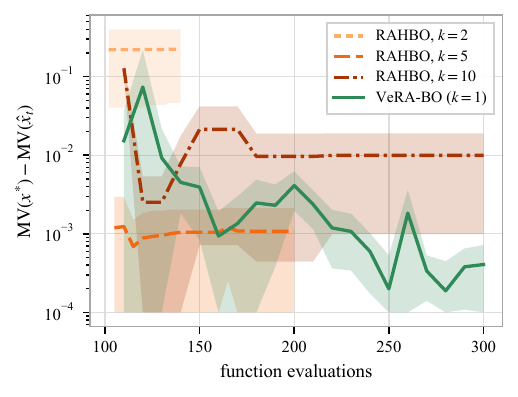}
\includegraphics[width=0.44\textwidth]{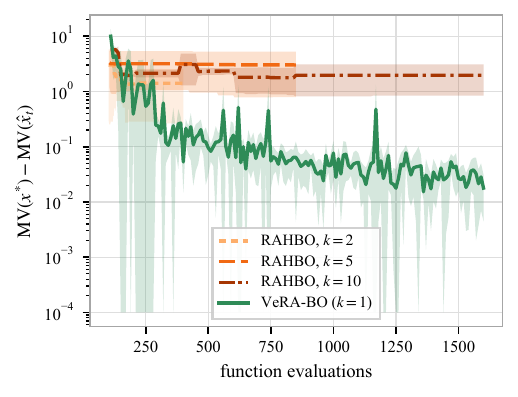}
\caption{Replication-dial ablation on Sine (left) and Branin(right): RAHBO with $k\in\{2,5,10\}$ replications per query (shades of orange, distinct line styles) against replication-free VeRA-BO ($k=1$, solid green). Fewer replicates per site mean more sites per budget and faster convergence on the evaluations axis; $k=1$ is the fast extreme of this dial, reachable only by a surrogate that pools residuals across inputs.}
\label{fig:ablation}
\end{figure*}

Figure~\ref{fig:tradeoff} places every reported design of the synthetic benchmarks in the risk--return plane, and Figure~\ref{fig:hporegret} shows the RF regret curves referenced in the main text; the two-sided replication dilemma is directly visible in the latter, where RAHBO-$k{=}2$ (light, most sites) is the \emph{worst} replication-based variant while on Branin (Figure~\ref{fig:ablation}) $k=2$ is the best. Table~\ref{tab:xgb} and Figure~\ref{fig:xgbregret} report the XGBoost benchmark, and Table~\ref{tab:throughput} the throughput accounting referenced in the main text: the number of evaluations spent per queried site and the resulting number of distinct designs visited within the fixed budgets.

\begin{table*}[tp]
\centering
\setlength{\tabcolsep}{4pt}
\begin{small}
\begin{tabular}{@{}lccc@{\hspace{14pt}}ccc@{}}
\toprule
 & \multicolumn{3}{c@{\hspace{14pt}}}{XGBoost tuning, $\alpha=200$ ($\MV^{*}=0.7961$)} & \multicolumn{3}{c}{XGBoost tuning, $\alpha=1000$ ($\MV^{*}=0.7919$)} \\
Method & $f(\hat{\xx}_N)$ & $\rho^2(\hat{\xx}_N)\,[10^{-5}]$ & $r_N$ & $f(\hat{\xx}_N)$ & $\rho^2(\hat{\xx}_N)\,[10^{-5}]$ & $r_N$ \\
\midrule
GP-UCB & $0.796 \pm 0.001$ & $1.44 \pm 0.64$ & $0.0026 \pm 0.0017$ & $0.796 \pm 0.001$ & $1.44 \pm 0.64$ & $0.0099 \pm 0.0067$ \\
MV-BTS-RED & $0.791 \pm 0.004$ & $0.69 \pm 0.46$ & $0.0063 \pm 0.0037$ & $0.792 \pm 0.005$ & $0.91 \pm 0.93$ & $0.0089 \pm 0.0075$ \\
RAHBO, $k=2$ & $0.796 \pm 0.001$ & $2.00 \pm 0.57$ & $0.0041 \pm 0.0019$ & $0.794 \pm 0.003$ & $2.26 \pm 0.88$ & $0.0201 \pm 0.0105$ \\
RAHBO, $k=5$ & $0.796 \pm 0.001$ & $1.65 \pm 0.81$ & $0.0039 \pm 0.0023$ & $0.795 \pm 0.001$ & $1.30 \pm 0.56$ & $0.0094 \pm 0.0054$ \\
RAHBO, $k=10$ & $0.796 \pm 0.001$ & $1.24 \pm 0.58$ & $0.0027 \pm 0.0016$ & $0.794 \pm 0.002$ & $0.97 \pm 0.38$ & $0.0076 \pm 0.0032$ \\
KS-MLHGP & $0.797 \pm 0.001$ & $1.90 \pm 0.51$ & ${0.0029 \pm 0.0013}$ & $0.797 \pm 0.007$ & $1.70 \pm 1.13$ & $0.0121 \pm 0.0115$ \\
\textbf{VeRA-BO (ours)} & $0.796 \pm 0.001$ & $1.20 \pm 0.47$ & $\mathbf{0.0021 \pm 0.0013}$ & $0.795 \pm 0.002$ & $0.86 \pm 0.54$ & $\mathbf{0.0050 \pm 0.0049}$ \\
\bottomrule
\end{tabular}
\end{small}
\caption{XGBoost hyperparameter tuning: true value, noise variance, and MV regret of the final reported configuration. Best regret in bold; GP-UCB is risk-neutral, hence $\alpha$-independent. The replication dial repeats the RF ordering: $k=2$ is the worst RAHBO variant at both risk levels.}
\label{tab:xgb}
\end{table*}

\begin{table}[ht]
\centering
\begin{small}
\begin{tabular}{@{}lccc@{}}
\toprule
Method & evals/site & sites (Sine) & sites (Branin) \\
\midrule
GP-UCB & $10$ & $30$ & $160$ \\
RAHBO & $10$ & $30$ & $160$ \\
MV-BTS-RED & $2$--$5$ & ${\approx}120$ & ${\approx}740$ \\
KS-MLHGP & $1$ & $\mathbf{300}$ & $\mathbf{1600}$ \\
\textbf{VeRA-BO (ours)} & $1$ & $\mathbf{300}$ & $\mathbf{1600}$ \\
\bottomrule
\end{tabular}
\end{small}
\caption{Throughput at a fixed evaluation budget ($N=300$ Sine, $N=1600$ Branin). ``evals/site'' is the replication count $k$ (fixed) or $n_t$ (adaptive); ``sites'' is the number of distinct designs evaluated over the whole run.}
\label{tab:throughput}
\end{table}

\begin{figure}[hbt!]
\centering
\includegraphics[width=0.95\columnwidth]{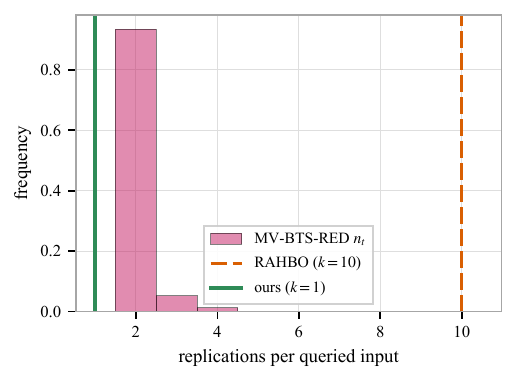}
\caption{Replications per queried input: adaptive $n_t$ of MV-BTS-RED (histogram) versus the fixed $k=10$ of RAHBO and $k=1$ of VeRA-BO.}
\label{fig:replications}
\end{figure}

Figure~\ref{fig:replications} reports the distribution of the per-input replication counts $n_t$ selected by MV-BTS-RED, pooled over rounds and seeds, against the fixed $k=10$ of RAHBO and the constant $k=1$ of the replication-free approach. MV-BTS-RED concentrates near its lower clip $n_t=2$ in quiet regions and expands replications only where the predicted variance is large, i.e., it spends its budget between the two extremes occupied by RAHBO and VeRA-BO. This locates the three methods on a single axis, namely evaluations per site, and the regret ordering in Figure~\ref{fig:regret} follows that axis monotonically on both benchmarks.

\textbf{Replication-dial ablation.} Figure~\ref{fig:ablation} isolates replication as the single causal factor by sweeping RAHBO's replication count $k\in\{2,5,10\}$ with the surrogate and acquisition held fixed, and placing VeRA-BO ($k=1$) at the extreme of the same dial. On Branin (Figure~\ref{fig:ablation}, right), the convergence speed of RAHBO improves monotonically as $k$ decreases from 10 to 2: fewer replicates per site mean more distinct sites per budget, and the variance GP still receives enough (noisier) variance observations to steer away from risk. Extrapolating the dial to its endpoint, $k=1$, is exactly the replication-free regime, which only a residual-pooling surrogate can reach, since at $k=1$ the sample variance of Eq.~\eqref{eq:sample-stats} is undefined. The Sine benchmark (Figure~\ref{fig:ablation}, left) tells the same story; because it is one-dimensional with well-separated optima, all risk-averse methods eventually identify the quiet optimum, so the ablation there primarily exposes differences in \emph{how quickly} the budget is converted into a confident report.

\textbf{VeRA-BO is robust to cross-fitting \texorpdfstring{$K$}{K}.}
\label{sec:ablation_cross_fitting} We ran VeRA-BO without cross-fitting and compared it with $K=5$ in the main text; Table~\ref{tab:crossfit-comparison} reports the results. Without cross-fitting, VeRA-BO achieves near-zero regret on Sine and a mean regret of $0.023$ on Branin. The recommended designs retain the low noise variances reported in the main comparison, approximately $0.01$ on Sine and $0.44$ on Branin. These results show that learning from single-evaluation residuals can still guide VeRA-BO to low-risk designs even when cross-fitting is disabled.

\begin{table}[t]
\centering
\small
\setlength{\tabcolsep}{4pt}
\begin{tabular}{@{}lcc@{}}
\toprule
Benchmark & No cross-fitting ($K=0$) & $K=5$ \\
\midrule
Sine   & $0.000357 \pm 0.000346$ & $0.000407 \pm 0.000350$ \\
Branin & $0.022887 \pm 0.022209$ & $0.017803 \pm 0.014922$ \\
\bottomrule
\end{tabular}
\caption{Results comparison under different cross-fitting folds (final MV simple regret, mean $\pm$ sample SD).}
\label{tab:crossfit-comparison}
\end{table}

\textbf{Initialization size.} We vary the initial design size under a fixed total budget using the single-pass VeBNN implementation. All 20 Sine runs return points on the same quiet peak, with true variance around \(0.010\), and all 20 Branin runs return points in the same quiet basin, with true variance around \(0.440\). Final regrets still vary with the allocation (Table~\ref{tab:initial-size}).

\begin{table}[t]
\centering
\small
\begin{tabular}{@{}lrrc@{}}
\toprule
Task & Total \(N\) & Initial \(n_0\) & \(r_N\) \\
\midrule
Sine & 200 & 25 & \(0.002039\pm0.002241\) \\
 & 200 & 50 & \(0.000440\pm0.000341\) \\
 & 200 & 75 & \(0.001418\pm0.001773\) \\
 & 200 & 100 & \(0.000555\pm0.000821\) \\
\midrule
Branin & 750 & 100 & \(0.052676\pm0.028339\) \\
 & 750 & 150 & \(0.075562\pm0.037136\) \\
 & 750 & 200 & \(0.088920\pm0.066671\) \\
 & 750 & 250 & \(0.112695\pm0.070904\) \\
\bottomrule
\end{tabular}
\caption{Initialization sweep (final MV simple regret, mean \(\pm\) sample SD over five seeds per setting).}
\label{tab:initial-size}
\end{table}

\textbf{Noise controls.} We replace the original Sine noise with zero noise or constant Gaussian noise with variance \(0.01\). Table~\ref{tab:noise-controls} reports the results. VeRA-BO has the lowest mean regret under constant noise, while the three baselines obtain lower regret without noise. VeRA-BO's variance RMSEs are \(0.00527\pm0.00021\) without noise and \(0.00602\pm0.00090\) under constant noise. The remaining variance error is visible even when the regret is small, while they don't have a high impact on the optimization process. According to the ablation results, VeRA-BO indicates the capacity for dealing with constant and noiseless BO problems; however, if the noise variance is known to be constant, we recommend using standard BO.

\begin{table*}[h]
\centering
\small
\setlength{\tabcolsep}{5pt}
\begin{tabular}{@{}lcccccc@{}}
\toprule
& \multicolumn{3}{c}{Noiseless} & \multicolumn{3}{c}{Constant noise} \\
\cmidrule(lr){2-4}\cmidrule(l){5-7}
Method & \(f(\hat{\xx}_N)\) & \(\rho^2(\hat{\xx}_N)\) & \(r_N\)
       & \(f(\hat{\xx}_N)\) & \(\rho^2(\hat{\xx}_N)\) & \(r_N\) \\
\midrule
GP-UCB & \(1.000\pm0.000\) & \(0\) & \((3.75\pm5.69)\times10^{-8}\)
       & \(0.9945\pm0.0034\) & \(0.01\) & \(0.00548\pm0.00343\) \\
MV-BTS-RED & \(1.000\pm0.000\) & \(0\) & \(0\)
           & \(0.9926\pm0.0074\) & \(0.01\) & \(0.00739\pm0.00736\) \\
RAHBO & \(1.000\pm0.000\) & \(0\) & \((4.51\pm6.03)\times10^{-8}\)
      & \(0.9941\pm0.0041\) & \(0.01\) & \(0.00592\pm0.00412\) \\
VeRA-BO & \(0.9999\pm0.0001\) & \(0\) & \(0.000126\pm0.000104\)
        & \(0.9999\pm0.0001\) & \(0.01\) & \(0.000132\pm0.000071\) \\
\bottomrule
\end{tabular}
\caption{Sine noise controls at \(N=300\) with five seeds per setting.
True mean and final MV simple regret are reported as mean \(\pm\) sample
standard deviation. The true noise variance is fixed in each setting.}
\label{tab:noise-controls}
\end{table*}

\textbf{BO versus uniform sampling.} On heteroscedastic \emph{Sine}, we pair initialization and model training across five seeds and evaluate global predictions at 21 checkpoints from $N=100$ to $300$. Mean MSE averaged over checkpoints is $0.0314$ for BO and $0.0255$ for uniform sampling. The corresponding joint prediction distances, combining mean and aleatoric standard-deviation errors, i.e., Wasserstein distance, are $0.1838$ and $0.1742$. This observation aligns with the target of Bayesian optimization, which seeks the optimum instead of global fitting accuracy. Specifically, the optimization procedure would improve the overall accuracy of the surrogate, while it is less efficient than active learning for global fitting.

\FloatBarrier
\section{Practical Guidance and Design Choices}\label{app:guidance}
We collect here the design decisions that most affect the behavior of the replication-free optimizer, as a guide for practitioners.

\textbf{When to prefer replication-free optimization.} 
\label{sec:abalation_when_to_use}
The method is most advantageous when (i)~each evaluation is genuinely expensive, so that the evaluation budget rather than surrogate compute is the binding constraint; (ii)~the noise field $\rho^2$ is spatially smooth, so that residuals from nearby single-shot queries jointly identify the local variance; and (iii)~the design space is large enough relative to the budget that visiting more sites materially improves coverage. When evaluations are cheap and abundant, a replication-based GP method keeps its kernel matrix small and may be preferable; when the noise field is rugged or the signal-to-noise ratio is extreme, replication provides a more direct and robust variance estimate.

\textbf{Number of particles.} 
\label{sec:abalation_number_particles}
The epistemic uncertainty in Eq.~\eqref{eq:epi} is a Monte Carlo estimate over $S$ pSGLD particles; too few particles make the exploration bonus noisy, while too many increase memory and per-round prediction cost linearly. We found $S=40$ thinned particles to be a stable default across all benchmarks. Because the particles are stored as state dictionaries and predictions are batched through a single functional forward pass, the marginal cost of an additional particle is a matrix multiply, not a retrain.

\textbf{Cooperative training schedule.} 
\label{sec:ablation_training_schedule}
The three-stage schedule matters: warming up the mean network before fitting the variance head prevents the variance network from absorbing systematic mean error as spurious ``noise,'' a well-known failure mode of jointly trained mean--variance networks, and cross-fitted residual targets prevent in-sample overfitting of the mean from deflating them. Freezing the mean during variance fitting, then sampling the mean posterior under the fixed heteroscedastic likelihood, keeps the two uncertainty channels disentangled. Warm restarts from the previous round's weights (rather than reinitializing each round) would further reduce wall-clock cost and is a natural engineering improvement.

\textbf{Batch size.} A larger batch $q$ amortizes the surrogate refit over more evaluations per round and increases throughput on parallel experimental platforms, at the cost of some within-round diversity because all $q$ points share one surrogate. With $q=10$ we observed no degradation relative to sequential selection on these benchmarks, consistent with reports that joint MC batch acquisitions preserve quality at moderate batch sizes \citep{balandat2020botorch}.

\textbf{Reporting.} The pessimistic reporting rule of Eq.~\eqref{eq:report} is important: reporting the acquisition-optimal (optimistic) point would systematically over-report performance in high-noise regions. Using the aleatoric penalty aligns the reported design with the risk-averse objective and, empirically, is what prevents the reported variance from drifting upward late in optimization.

\textbf{Input and output scaling.} We normalize inputs to the unit cube using the (known) domain bounds and standardize outputs before training, undoing the output transform when the aleatoric variance is fed into the acquisition. This scaling is not cosmetic: it places the epistemic and aleatoric channels on the same output scale so that a single default confidence multiplier is meaningful across problems, and it keeps the variance network's Gamma head in a well-conditioned range; the aleatoric variance is mapped back to the original units by the \emph{square} of the output scale. Mismatched scaling is, in our experience, the most common cause of a variance network that either collapses to a constant or overwhelms the mean signal.

\textbf{Failure modes to watch.} Two symptoms indicate that the disentanglement has broken down and should trigger a diagnostic. If the epistemic spread $\sep$ fails to shrink in well-sampled regions, the pSGLD chain has likely not mixed; the remedy is to lengthen the burn-in or lower the step size. If the aleatoric estimate $\sal$ tracks the mean residual magnitude rather than the true noise, the mean network is underfit and its systematic error is being misattributed to noise; the remedy is to lengthen the warm-up stage before fitting the variance head. Both are cheap to detect by monitoring the two uncertainties on held-out inputs across rounds.

\end{document}